# Enhancing Trust in Automated Banking: An Explainable Deep Learning Approach to Forged Cheque Signature Verification

**Gopinath Behera, Vadlamani Ravi**[1]

Centre for Artificial Intelligence and Machine Learning
Institute for Development and Research in Banking Technology (IDRBT)
Castle Hills Road #1, Masab Tank, Hyderabad – 500057, INDIA
Email: beheragopinath376@gmail.com, vravi@idrbt.ac.in

## Abstract

Signature verification on cheques is still central to how banks confirm a transaction is legitimate. Despite the rise of digital payments, cheques remain common, especially among corporate and institutional users. Manual verification is slow, depends on the reviewer's judgment, and doesn't hold up when banks process large volumes daily. An automated system that produces consistent, explainable decisions would help. This paper presents a two-stage framework for cheque signature verification: detection, then verification. The detection stage uses a YOLO-based object detector trained to locate cheque components (signature, date, payee, legal amount, courtesy amount). One risk with this setup is positional bias: the model learns where a field usually appears instead of what it looks like. To prevent that, we trained on ten cheque layouts with fields in different positions, forcing the model to learn each component's visual and semantic features rather than its typical location. Once a signature is detected, we crop it, convert it to RGB, resize it while preserving aspect ratio, and normalise it using ImageNet statistics. A fine-tuned ResNet50 then classifies it as genuine or forged in a writer-dependent setup. We also apply XAI methods so decisions come with a visual explanation instead of a black-box output.

[1] Corresponding Author

# 1. Introduction

Cheque signature verification has been a core part of banking security for decades [16, 21, 29]. Digital payment systems continue to expand, but cheque-based transactions remain common, particularly in corporate banking, government payments, and high-value transfers. Before a cheque is cleared, the bank must confirm that the signature belongs to the account holder and that the transaction is authorised. This has traditionally been done by trained officers who compare the signature on the cheque against a stored specimen, relying on experience and visual judgment. The approach has been in use for a long time, but it has clear limitations. It is slow when cheque volumes are high, and it is subjective, since different officers can read the same variation in a signature differently. Genuine signatures also vary naturally from one instance to the next, sometimes enough to resemble a forgery, and fatigue or time pressure can further erode an officer's accuracy. The stakes on either side are real: accepting a forged signature can cause financial loss, while rejecting a genuine one can damage a customer's trust in the bank. This points to the need for an automated system that produces consistent, reliable results.

Automating this task is not simply a matter of image classification [12, 15, 45, 46]. A cheque is a structured document containing printed text, handwritten fields, and security patterns, and the signature itself takes up only a small part of the image, so a model trained on the full cheque risks learning background features rather than the signature. Layout is another complication, since field positions for the signature, date, and amount are not standardised across banks, which makes detection harder. Verification then brings its own difficulty, because handwriting is inherently variable. Even a single person's genuine signatures differ depending on writing speed, pen pressure, and angle, while a skilled forgery can come close enough to a genuine signature to confuse a simple visual comparison. The model therefore needs to pick up on detailed, stroke-level patterns rather than surface-level shape.

To address these problems, the system described here is trained across multiple cheque layouts, which improves generalisation and reduces positional bias. It also follows a writer-dependent setup, learning the signature patterns of specific, pre-registered individuals and verifying against those patterns, which mirrors how banks actually onboard customers. Grad CAM++ is included for explainability, producing heatmaps that show which regions of the signature drove the model's decision, which adds transparency and makes it easier to check that the model is behaving as expected. The aim of this work is a structured, reliable, and explainable cheque signature verification system suited to realistic banking conditions, combining detection, classification, and interpretability into a single pipeline.

# 2. Literature Survey

This section reviews existing research on handwritten bank cheque processing, forgery detection, and signature verification before presenting the proposed framework. Prior work in this area draws on classical image processing, handcrafted feature engineering, and deep learning, with individual studies typically solving one piece of the problem, amount recognition, alteration detection, or signature authentication, without covering the others. The following discusses this progress and the gaps that remain.

Akbari et al. [49] built the Persian Handwriting Bank Checks (PHBC) database, a public benchmark of handwritten cheque images with segmented fields for legal and courtesy amounts, dates, receiver names, account numbers, and genuine and forged signatures. They tested it with a full pipeline of preprocessing, feature extraction, neural network and SVM recognition, and signature verification, reaching 76% accuracy on handwritten dates, 73% on courtesy amounts, and a 12.25% average error rate for signature verification. The paper is really about establishing the database rather than delivering a complete cheque verification system, and those accuracy numbers show how much handwriting variation and document quality still trip up recognition.

Raghavendra et al. [50] treated cheque alteration detection as a pattern recognition problem. Their pipeline runs preprocessing, morphological operations, horizontal projection, connected component analysis, morphological thinning, run-length encoding, and a trimmed mean threshold to flag overwritten or illegally modified handwriting, marking the altered regions with bounding boxes. Tested on 150 Indian bank cheques collected from four banks (Canara, SBI, Kotak, and UBI), it reached 91.25% detection accuracy with a 0% false acceptance rate and 8.75% false rejection rate. The scope stops at handwritten overwriting, though; the authors didn't test it against larger, more varied real-world fraud, different ink types, or altered printed content.

Agrawal et al. [51] combined image processing and deep learning to cut down manual work in cheque clearance. Their system segments out the IFSC code, cheque number, account number, legal amount, courtesy amount, and signature, then applies OCR to printed text and a CNN to handwritten amounts. Signatures go through SIFT feature extraction and SVM classification. Using the IDRBT dataset (114 cheque images) alongside MNIST and EMNIST, they got 99.14% accuracy on handwritten digits, 97.7% on printed text, and 98.10% on signature verification. The catch is that the framework leans on standardised CTS-2010 layouts and cleanly segmented regions, so it's unclear how it would hold up against the noisy, damaged, or non-standard cheques banks actually deal with.

Helli and Moghaddam [52] took a different route for detecting forged handwriting, building a Feature Route Density Matrix (FRDM) from two feature types: macro features describing overall handwriting shape via Gabor and XGabor filters, and micro features that estimate pen pressure, writing speed, and hand tremor from a scanned image alone. The handwriting is converted into a graph, its longest path traced to build the density matrix, and seven statistical micro features pulled from that. PCA reduces the dimensionality before classification, which uses a Weighted Euclidean Distance classifier and a positive-only SVM, since no forged samples exist for training. On a self-collected Persian dataset (common financial words like "one," "thousand," "million," and "billion," written by 25 people at 1200 dpi, including genuine, random, unskilled, skilled, and mimic forgeries), the WED classifier came out on top: 97% correct acceptance of genuine writing and up to 87% correct rejection of forgeries. It's a heavy setup, though, dependent on 1200 dpi scans and hand-engineered features, which makes it slow to run and hard to adapt to lower-quality images or handwriting in other languages.

Abdulhussien et al. [53] built an offline Arabic signature verification system around hybrid features, a Quantum Inspired Genetic Algorithm (QIGA) for feature selection, and a One-Class SVM classifier. Preprocessing runs through grayscale conversion, median filtering, binarisation, segmentation, isolated-pixel removal, skeletonisation, and thinning. Features come from three sources: SURF descriptors, LBP and Edge Direction Matrix Statistics texture features, and Curvelet Transform features, fused together through early concatenation. The QIGA step encodes candidate feature subsets as quantum bits and uses quantum rotation gates to search more broadly without converging too fast, and the OC-SVM then learns from genuine signatures alone, which lets it catch skilled forgeries without needing forged examples to train on. Across three benchmarks, SID-Arabic, CEDAR, and UTSIG, the equal error rate improved by roughly 10 to 20% over a standard genetic algorithm, without adding computational overhead. Even so, getting there takes several preprocessing and hand-crafted feature stages, so the pipeline ends up more complex than a modern end-to-end deep learning system.

Roy and Bag [54] approached document forgery from the ink side, looking at word-level alterations in cheques, contracts, bills, wills, and cash memos, where someone appends or edits a word using a pen with nearly matching ink colour. Rather than chemical analysis, they treat this as binary classification on 300 dpi scans: extract the word, remove the background with K-means, isolate the ink pixels, then pull a 57-dimensional feature vector per word from the YCbCr colour space and grayscale image, mean, mode, standard deviation, Legendre and Tchebichef moments, gradient features, and ink trace thickness and height. Word pairs get built and classified with MLP, RBF-SVM, and Random Forest, tested under 1-pen and 2-pen leave-out validation with 10-fold cross-validation. On the IDRBT dataset, 112 forged cheques written with 7 blue and 7 black ballpoint pens across several volunteers, the approach picked up on word-level ink forgery reliably, giving a cheap, non-destructive alternative to forensic lab work. Still, it's built on hand-engineered features and multiple preprocessing steps, which limits how well it would scale or generalise to messier real-world forgery cases.

Chaitanyaswami et al. [55] went after a harder problem: overlapping and faded handwriting in cheques, plus authenticity checks, using a multi-stage deep learning pipeline. It starts with median filtering and ST-CLAHE for image enhancement, then Intelligent Character Recognition to separate handwritten from printed text. Overlapping handwriting gets segmented with Pseudo Letter Height-Based Segmentation, and badly faded writing is restored through texture inpainting combined with a Sobel Sparse Marr-Hildreth edge detector. A fine-tuned Nanonets OCR model extracts the date, name, amount, and signature fields, and a new Sigmoidal Growing Cosine Intermap Pooling CNN (SGCIP-CNN) makes the final genuine-versus-forged call. They tested across five datasets: CID (10,000 images), FRSD (1,020 signatures), UTSig (8,280 Persian signatures), ICDAR2011 (about 1,000 multilingual documents), and CFC (4,500 cheques), using 70/15/15 splits and 5-fold cross-validation on the smaller sets. Results: 98.76% classification accuracy, 98.83% precision, 99.13% recall, 98.97% F1, 98.79% overall cheque classification accuracy, and 91.5% OCR accuracy after restoring faded text, clearly beating standard OCR and CNN baselines on noisy, overlapping, degraded cheques. The tradeoff is complexity: the pipeline runs through several sequential stages and depends on a proprietary component (Nanonets OCR), which makes it harder to reproduce and heavier to deploy in real time without solid compute behind it.

# 3. Problem Statement

Reliable cheque signature classification has to hold up under real banking conditions, which bring several challenges at once. The signature itself only occupies a small part of the cheque, and the rest of the image is full of other handwritten and printed elements, so the model has to learn to focus on the signature rather than the background around it. Layouts also differ from bank to bank, with field positions that aren't fixed, so the model needs to generalise across layouts instead of depending on where a signature usually sits. There's also the problem of intra-person variability: a single person's genuine signatures aren't identical to each other, since writing speed, pressure, and angle all shift slightly each time [19]. Skilled forgeries make this harder still, since they can resemble a genuine signature closely enough that only subtle stroke-level differences give them away. On top of all this, banking systems need decisions that can be explained, not just a black box output [23].

Given these challenges, the goal of this work is an end-to-end cheque signature verification system that can detect signature regions accurately across different cheque layouts and stay robust when the layout changes. The system keeps stroke-level detail intact during preprocessing, classifies genuine and forged signatures correctly in a writer-dependent setup, and gives a visual explanation for each decision it makes. It also keeps the false acceptance of forged signatures low, so security isn't traded away for convenience.

# 4. Motivation and Contribution

This work is motivated by practical problems banks face in signature verification, a task where security matters more than almost anything else. Any automated system built for this has to meet strict reliability standards, since it feeds directly into financial transactions, so accuracy and trustworthiness aren't optional. One driver is simple operational efficiency: manual verification gets slow and hard to manage as cheque volumes grow, and an automated system can cut processing time and take some of that load off banking staff. A second driver is robustness to layout variation. Cheque templates aren't uniform in practice, and field placements shift from bank to bank, so a detection model trained on just one layout risks learning fixed positions rather than real visual features. To get around this, we use a dataset spanning ten different cheque layouts, which pushes the model to generalise across structural differences instead of memorising where things sit. There's also the fact that banks typically verify signatures for customers who are already registered, which is why we adopt a writer-dependent setup, where the model learns the signature characteristics of specific individuals and tells genuine from forged for those individuals. Interpretability matters too, since banking runs under regulatory conditions that require decisions to be explainable, and a rejected cheque needs a clear reason attached to it. To support that, we integrate Grad CAM++, which highlights the regions of a signature that shaped the model's decision.

The main contributions of this work are as follows. We design a structured end-to-end cheque signature verification framework that combines detection, classification, and explainability. We build a multi-layout cheque dataset with ten distinct templates to prevent the detection stage from memorising fixed positions. A YOLO based object detection model is trained to locate multiple cheque components, which improves the model's understanding of cheque structure overall. Stratified sampling is applied per person and per label to keep training and validation splits balanced. RGB-based preprocessing with aspect ratio preservation is used to avoid distorting signature strokes. A pretrained ResNet50 is fine-tuned for binary classification under a writer-dependent protocol covering twelve individuals, and Grad CAM++ is integrated to give a visual account of each decision. The system is evaluated using accuracy, precision, recall, F1 score, AUC, and a confusion matrix, giving a full picture of its performance. Together, these contributions produce a system that holds up under layout variation and fits the demands of regulated banking environments.

# 5. Proposed Methodology

The system is built as a two-stage pipeline, detection followed by verification, and that separation matters: it keeps the classifier focused on the signature region itself, rather than letting it get pulled in by other content on the cheque. Each stage is implemented as its own module, so it can be trained and evaluated independently, which makes the whole thing easier to debug and more robust overall.

The pipeline starts with a cheque image, which YOLO11 processes to detect the different cheque components. From the detected regions, the signature area is extracted for further processing. These extracted signatures are then split using stratified random sampling, so the training and validation sets stay balanced person by person. Next, each signature image goes through RGB preprocessing with aspect ratio preservation, which keeps the stroke patterns from getting distorted. The processed images are then fed into a fine-tuned ResNet50 that classifies each one as genuine or forged. Finally, Grad CAM++ is applied to generate a visual explanation, highlighting the parts of the signature that drove the model's decision. Figure 1 shows the full workflow.

## 5.1 Cheque Component Detection

The first stage handles object detection on the cheque image, using a YOLO based model trained specifically on annotated cheque datasets [3, 4]. Rather than training it to find only signatures, we train it to detect several cheque components at once, including the signature, date, payee, legal amount, and courtesy amount, and this is deliberate. A model trained on signatures alone can easily confuse the target region with other handwritten elements like payee names or amounts, so labelling multiple elements gives the detector a sense of the cheque's broader structure. We also use ten distinct cheque layouts drawn from a publicly available dataset, and these layouts differ quite a bit in background patterns, field positions, and overall design. That variation stops the detector from just memorising fixed coordinates for where a signature sits and forces it to actually recognise the signature area from its visual characteristics.

At inference time, the cheque image goes through the YOLO model with a confidence threshold of 0.25, which outputs bounding boxes and class predictions. Of the detected objects, we keep only the box corresponding to the signature class, and add a small padding margin around it so the outer strokes of the signature aren't cut off. If no signature is detected, the system stops there and doesn't move on to classification, which avoids incorrect predictions caused by a missing region.

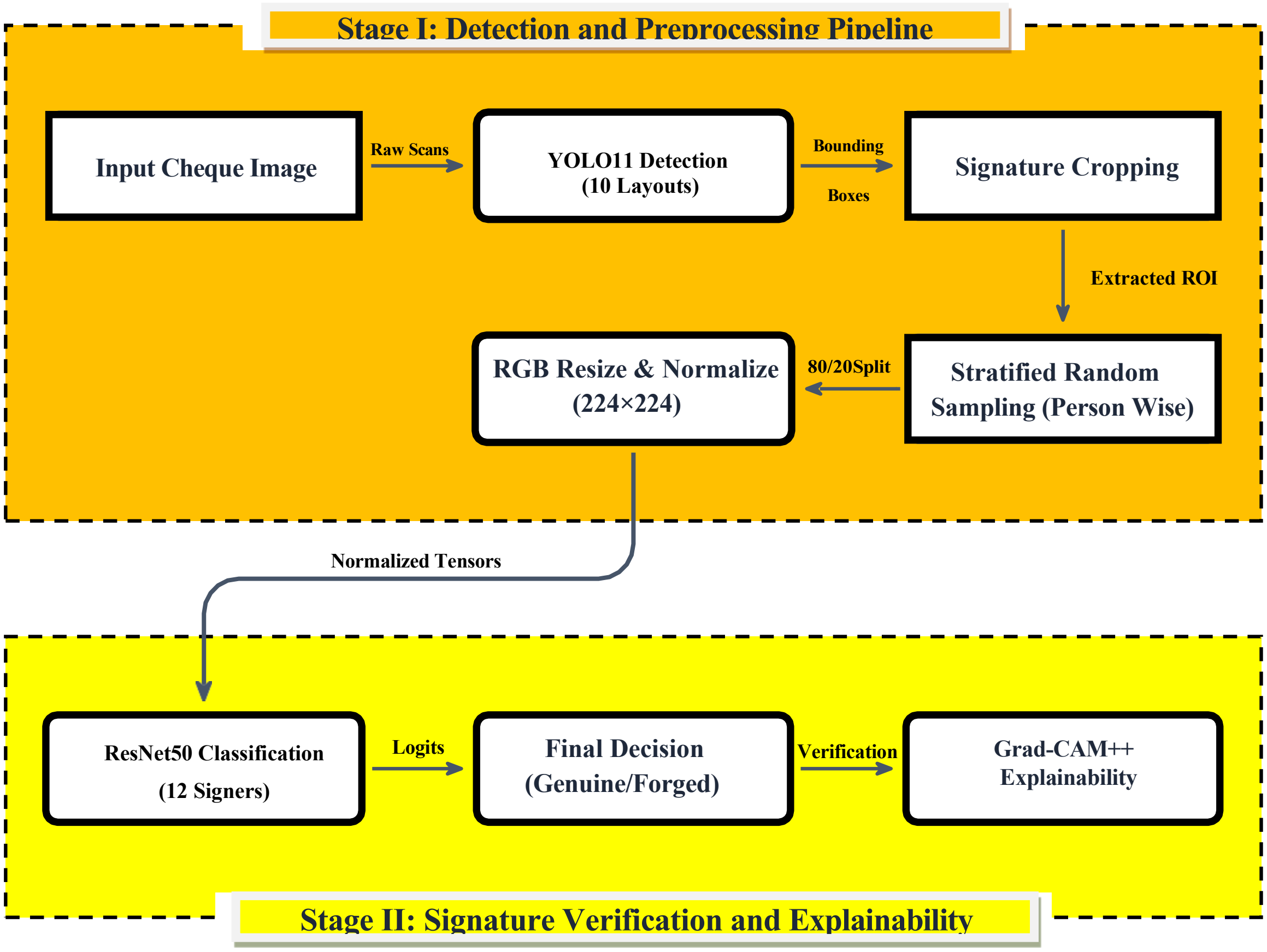

Figure 1: Cheque signature verification pipeline: YOLO cropping, deep learning classification, Grad-CAM++

## 5.2 Signature Region Extraction

Once we have the bounding box coordinates, the signature region is cropped straight from the original cheque image. This step does a lot of work on its own: isolating just the relevant region cuts out most of the noise, along with background security patterns, printed text, and any irrelevant handwritten fields nearby, so the classifier that comes after has nothing left to look at but stroke-level detail. That's really the point of cropping this way: it pushes the model toward learning what actually makes a signature genuine or forged, instead of picking up on layout patterns from the cheque as a whole.

## 5.3 Training Protocol and Data Splitting

Before any preprocessing happens on the cropped images, we partition the dataset carefully to avoid data leakage. The verification model works under a writer-dependent protocol, which reflects how banks actually operate: customers are registered in advance, and the system checks a signature against a known individual rather than against the world at large. So the classifier is trained and evaluated on signatures from twelve specific individuals, with stratified random sampling applied per person and per label, genuine and forged, to keep the evaluation fair. For each of the twelve people, we split the data 80/20, putting 80% of both their genuine and forged signatures into training and holding the remaining 20% back for validation. This keeps every person represented in both sets, preserves the 2 to 1 ratio of genuine to forged samples exactly, and stops any one individual from dominating the dataset. For reproducibility, we fix the random seed across Python, NumPy, and PyTorch, and enforce deterministic GPU operations [38]. We also apply a light amount of data augmentation, small rotations of plus or minus 5 degrees and minor brightness or contrast shifts, but only on the training set. Horizontal flipping is left out entirely, since a signature's validity depends heavily on its direction.

### 5.4 RGB Preprocessing Strategy

After the data split, the cropped signature regions still need to be formatted for the network, and this preprocessing step matters more than it might seem, since it shapes what features the model can even learn. Many traditional signature verification systems convert images to grayscale or apply binarisation thresholding, but we keep the RGB format here on purpose, for three reasons: variations in stroke intensity can carry useful discriminative information, ink colour differences shouldn't be allowed to bias the model artificially, and the ResNet50 backbone we use is pretrained on RGB ImageNet data anyway.

The cropped signatures go through a short sequence of steps before classification. First, each image is converted from OpenCV's default BGR format to RGB [44]. Then it's resized while strictly preserving its aspect ratio, since resizing without that constraint can distort the strokes and warp the geometric relationships between curves. To avoid that, we compute a scaling factor based on the larger dimension and pad the resized image with a black background to centre it on a $224 \times 224$ canvas [43]. Finally, we normalise using standard ImageNet statistics (mean 0.485, 0.456, 0.406; standard deviation 0.229, 0.224, 0.225) so it's compatible with the pretrained weights and training stays stable [24, 37]. What comes out of this stage is a normalised $224 \times 224 \times 3$ tensor, ready to be classified.

### 5.5 Signature Classification Using ResNet50

At the core of the verification system is a deep convolutional neural network that classifies the preprocessed tensors, and we chose ResNet50 as the backbone for a few reasons: its residual connections give it strong deep feature extraction, its parameter count stays manageable, and it fine-tunes stably [5]. Rather than training from scratch, we initialise it with ImageNet pretrained weights, which gives it a head start on general visual recognition. From there, we take a targeted fine-tuning approach, freezing the early layers and unfreezing only the last residual block, layer4, so it can adapt specifically to signature-level patterns. The final fully connected layer is swapped out for a single neuron, since this is binary classification. We train for 30 epochs using the Adam optimiser, a learning rate of 1e-4, and a batch size of 16 [25, 39], with BCEWithLogitsLoss as the loss function. The network's raw output is a single logit, which passes through a sigmoid to become a probability between 0 and 1. From there, the decision rule is simple: anything above 0.5 is classified as forged, and anything at or below 0.5 is classified as genuine.

### 5.6 Evaluation Metrics

Because signature verification is such a security sensitive task, accuracy alone doesn't tell you enough about whether the system can be trusted. To get a fuller picture, we compute several metrics: accuracy, precision, recall, F1 score, and the area under the ROC curve, or AUC [27, 40]. Accuracy captures overall correctness, precision looks at how many of the signatures predicted as genuine actually are, and recall measures how well the system catches forged signatures, which matters a great deal in banking, since missing a forgery is exactly the failure fraud prevention exists to avoid. AUC adds another layer, showing how well the genuine and forged classes separate across different classification thresholds rather than just at one fixed cutoff. We also generate a detailed confusion matrix to track true genuine predictions, true forged predictions, false acceptances (a forged signature wrongly accepted as genuine), and false rejections (a genuine signature wrongly flagged as forged).

### 5.7 Explainability Using Grad-CAM , Grad-CAM++ and EigenCAM

Since this framework is built for a regulated banking environment, explainability isn't optional; the system must support its decisions with visual evidence. To that end, we implement Grad-CAM, Grad-CAM++, and EigenCAM [48] as post hoc explanation techniques [9, 10, 11], attaching them to the final residual block of the ResNet50 model, just before the fully connected layer. That layer is a good fit because it retains complex, high-level spatial features while preserving visual location information.

1. Grad-CAM computes gradients of the target class with respect to the feature maps, averages them into channel-wise weights, and applies a Relu. The result is a coarse localisation heatmap that is resized and overlaid onto the RGB signature image, giving a general sense of which regions influenced the network's decision.
2. Grad-CAM++ goes further by weighting gradients pixel by pixel, producing much sharper spatial localisation. This matters a lot here, since fine stroke details, subtle curve variations, and stroke intersections are usually what separate a genuine signature from a skilled forgery.
3. EigenCAM takes a different approach: instead of relying on gradients, it performs principal component analysis (PCA) on the activations themselves. By projecting the feature maps onto their dominant eigenvectors, EigenCAM highlights the most informative regions without requiring backpropagation. This gradient-free mechanism makes it more stable and less sensitive to noisy gradients, while still producing interpretable heatmaps. For signature verification, EigenCAM often emphasises global structural coherence capturing how strokes flow together complementing the fine-grained localisation of Grad-CAM++.

Comparing the three methods’ outputs during inference lets us visually check that the classifier is actually paying attention to stroke continuity, structural features, and global coherence, rather than latching onto background artefacts or paper texture by mistake.

## 5.8 Practical Implementation Using GUI

To show that the proposed system could actually be used in practice, we built a graphical user interface that brings the full pipeline- detection, classification, and explainability, together in one place [41, 42]. Through it, users can upload cheque images and let the trained models handle the rest automatically. Behind the interface, the uploaded cheque first goes through the YOLO detection model to locate the signature region; the detected signature is cropped and passed to ResNet50 for classification, and Grad CAM++ then generates a visual explanation highlighting the parts of the signature that mattered most to the decision.

The system supports two modes: single cheque verification and bulk processing. In single verification mode, a user uploads one cheque, and the interface shows the detection output, the cropped signature, and the Grad CAM++ visualisation, along with the predicted label, genuine or forged, and its confidence score. This mode works well for checking individual cheques and looking closely at what the model based its decision on. Figures 2 and 3 show this workflow, including the intermediate outputs and the explainability results.

Bulk processing is aimed at real banking use, where multiple cheque images, or an entire folder, can be uploaded at once and run through the same pipeline sequentially. Once processing finishes, the system builds a results table with the filename, prediction, verification status, confidence score, and Grad CAM++ output for every cheque, along with a summary dashboard covering statistics like total cheques processed, genuine signatures, detected forgeries, and processing time. Figures 4 and 5 show the batch interface and this results dashboard. Altogether, the GUI shows that the system can fit into real banking workflows, offering both usability and transparency by surfacing the intermediate steps and visual explanations alongside the final prediction.

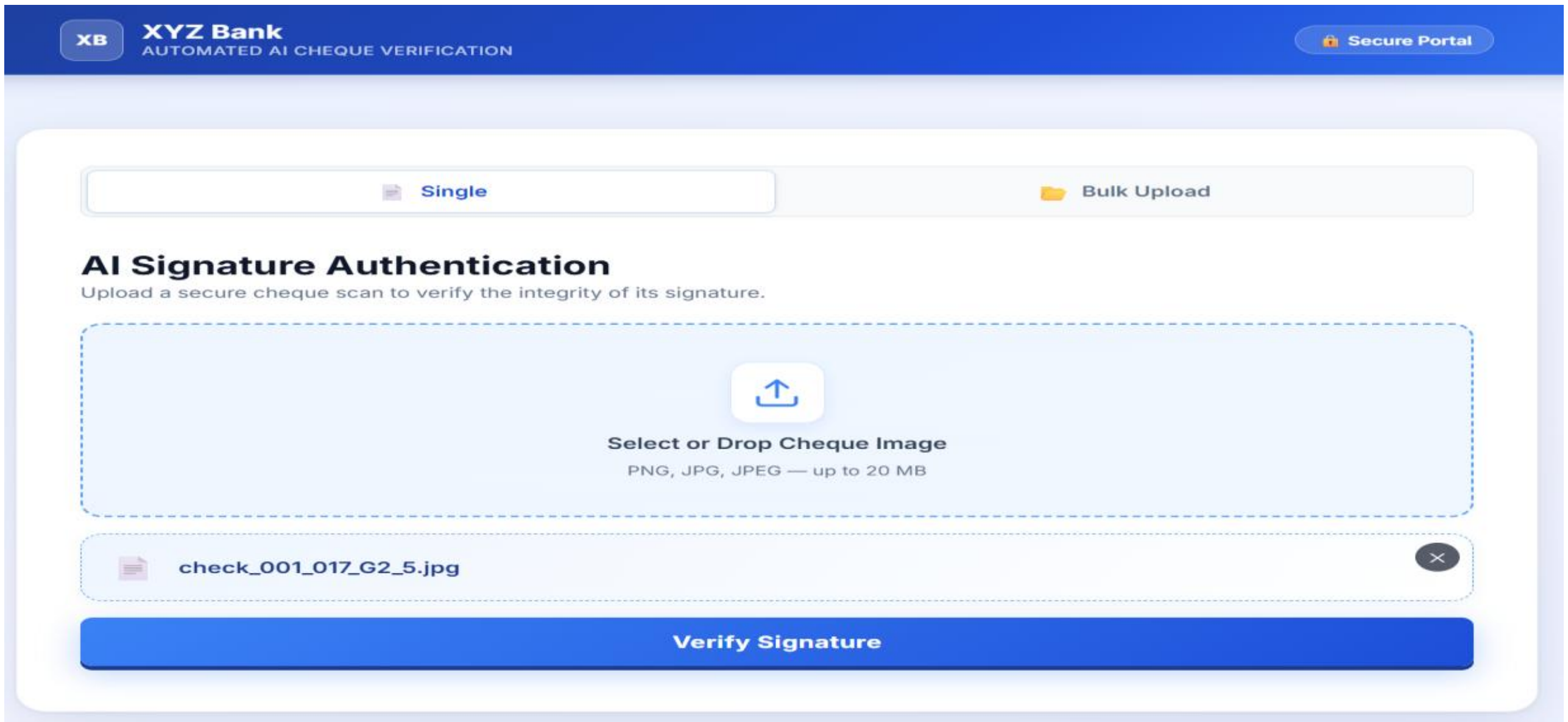

Figure 2**.** GUI interface for single cheque verification showing cheque upload and automated signature authentication.

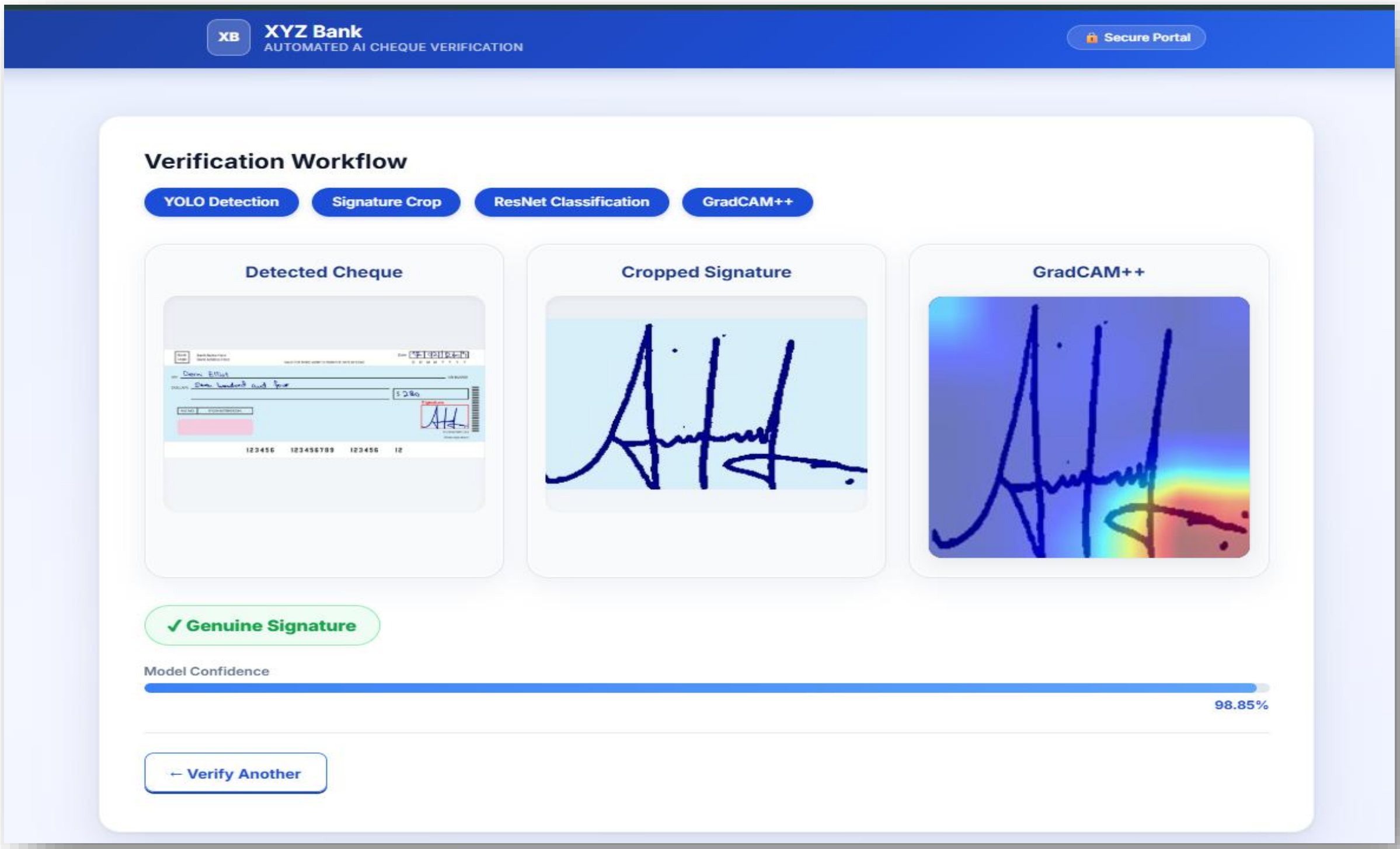

Figure 3**.** Verification workflow displaying the detected cheque region, cropped signature, and GradCAM++ visualization for explainable AI prediction

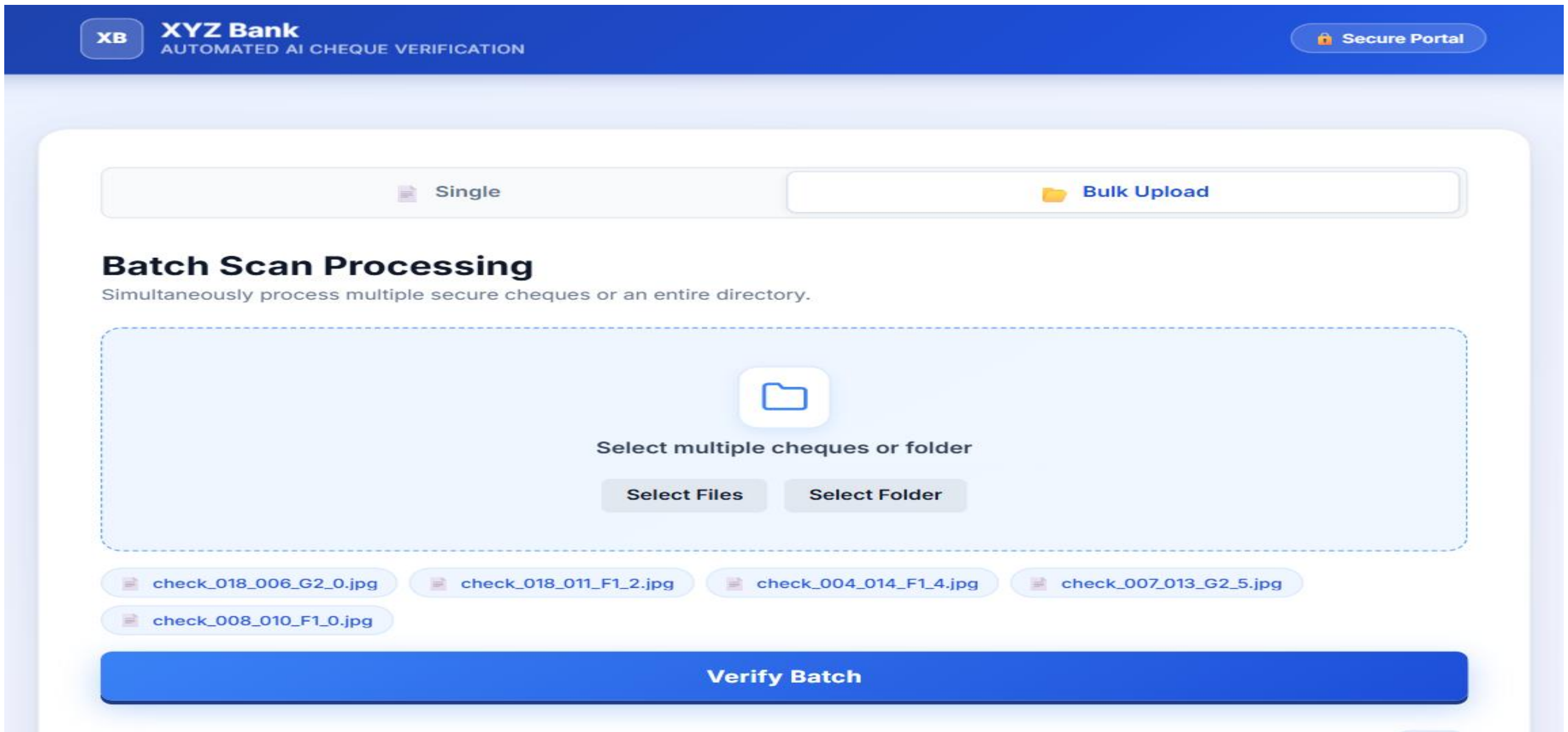

Figure 4**.** Batch cheque processing interface allowing multiple cheque images to be uploaded simultaneously.

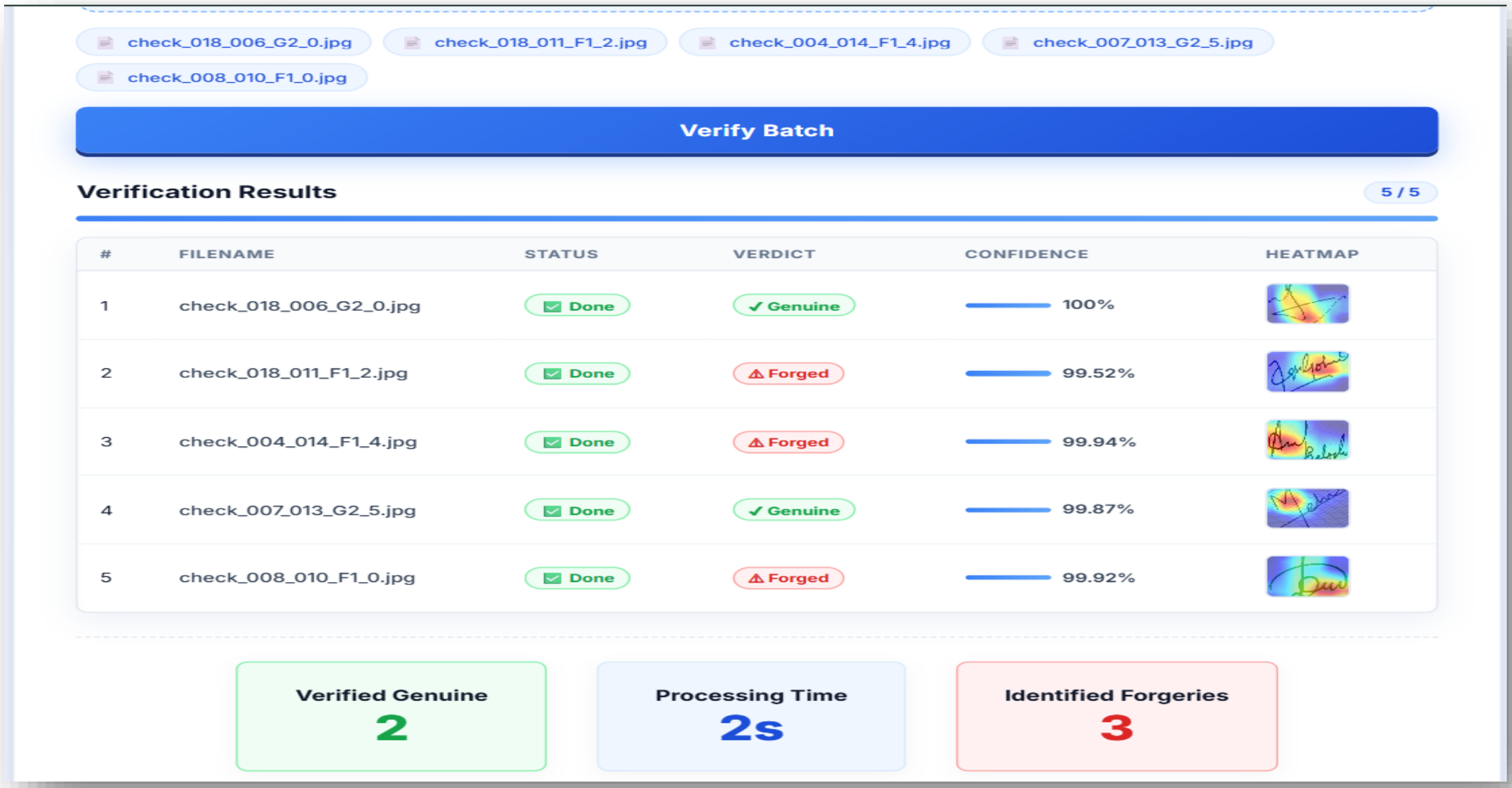

| # | FILENAME | STATUS | VERDICT | CONFIDENCE | HEATMAP |
|---|---|---|---|---|---|
| 1 | check_018_006_G2_0.jpg | ✅ Done | ✓ Genuine | 100% | |
| 2 | check_018_011_F1_2.jpg | ✅ Done | ⚠ Forged | 99.52% | |
| 3 | check_004_014_F1_4.jpg | ✅ Done | ⚠ Forged | 99.94% | |
| 4 | check_007_013_G2_5.jpg | ✅ Done | ✓ Genuine | 99.87% | |
| 5 | check_008_010_F1_0.jpg | ✅ Done | ⚠ Forged | 99.92% | |

Figure 5**.** Bulk verification results dashboard showing prediction results, confidence scores, and GradCAM++ visual explanations for each processed cheque.

# 6. Overview of Techniques Used

This section walks through the main techniques behind the proposed framework, not as a theoretical breakdown, but in terms of how each one actually contributes to the system as a whole.

## 6.1 YOLO for Cheque Component Detection

YOLO, short for You Only Look Once, is an object detection framework that predicts bounding boxes and class labels in a single forward pass [36]. Here, it forms the first stage of the pipeline, detecting the different components on a cheque. We train it on annotated cheque images labelled in COCO format, covering the signature, date, payee, legal amount, and courtesy amount.

YOLO fits this task well because it's fast and accurate at detecting components in structured documents like cheques. Since it processes the whole image in a single pass, it picks up on global context while still predicting local bounding boxes. Training across multiple cheque layouts helps make sure it learns the actual visual features of each component instead of leaning on fixed positions. In effect, YOLO acts as a preprocessing stage that isolates the signature region before classification even happens, cutting down noise and improving verification accuracy downstream.

## 6.2 ResNet50 for Signature Verification

ResNet50 is a deep convolutional network that relies on residual connections to keep training stable even at significant depth, since those connections help gradients flow across layers and cut down on the vanishing gradient problem. Here, we initialise it with ImageNet pretrained weights and adapt it for binary signature classification, combining transfer learning with domain adaptation: the low-level features stay as they are, while the high-level ones get adapted to signature patterns [22]. The model learns to tell genuine signatures from forged ones under a writer-dependent setup. We chose ResNet50 because it strikes a good balance between depth, performance, and computational cost, which makes it well suited to learning the kind of complex stroke patterns this task needs.

## 6.3 Writer-Dependent Learning

The verification stage runs on a writer-dependent protocol, meaning the model learns the signature characteristics of specific, registered individuals rather than trying to generalise across everyone. For this study, we selected twelve individuals, each with both genuine and forged signatures included, and used stratified sampling to keep the training and validation splits balanced. This mirrors how banking actually works: customers are pre-registered, and the system's job is to check whether a given signature matches that specific person's known writing style. Writer-dependent learning tends to outperform writer-independent approaches for this reason, since the model can focus on one person's patterns rather than trying to generalise across many.

### 6.4 Grad-CAM, Grad-CAM++ and EigenCAM for Explainability

Grad CAM is a gradient based method that produces a coarse heatmap showing which regions of an image most influence a CNN's decision [9, 10]. Grad CAM++ builds on this by adding pixel level weighting, giving sharper and more precise localization. We use both Grad CAM and Grad CAM++ to identify which regions of a signature drive the classification decision [9, 10, 23]. Together they confirm that the model is responding to signature strokes rather than background artefacts, something that matters in banking, where interpretability isn't optional. EigenCAM works differently. It skips backpropagation entirely and instead applies principal component analysis (PCA) to the activations, projecting them onto dominant eigenvectors to highlight the most informative regions [48]. The result is a stable heatmap that emphasizes the overall structural coherence of the signature, useful for checking whether the classifier is attending to the flow and connectivity of the strokes rather than noise.

Together, YOLO handles detection, ResNet50 handles classification, and Grad CAM, Grad CAM++, and EigenCAM handle explainability. These three form the technical backbone of the system, balancing performance with the transparency a regulated banking environment requires.

# 7. Dataset Description

For this study, we use the SSBI, or Synthetic Signature Bank Instrument, dataset, which the original authors introduced in their published Springer chapter and released publicly on GitHub [1, 2]. It's built specifically for cheque security research and supports both object detection and signature verification tasks. According to the authors, the dataset was created in three stages: signature collection, signature processing and augmentation, and synthetic cheque generation across multiple layouts. We use the released dataset as is here [2], following the documented structure without changing how it was generated.

### 7.1 Signature Collection

EThe dataset includes signatures from nineteen individuals, spanning a mix of genders and ages between 20 and 40. Each person signed on a 4×2 grid sheet, which worked out to roughly sixteen genuine signatures per participant. To build in some natural variation, half the participants used black ballpoint pens and the other half used pencils, which gave a spread of stroke thickness, texture, and intensity across the dataset. For forgeries, three individuals practised copying the genuine signatures until they could produce convincing, skilled forgeries, and each participant ended up with eight forged samples, four in pen and four in pencil. Between the natural variation in genuine signatures and the deliberate skill in the forged ones, the dataset ends up covering both sides of the problem realistically.

## 7.2 Signature Cropping and Annotation

Every signature sheet was annotated by hand, drawing a bounding box around each signature, and those boxes were then used to crop each sample out, leaving only the signature region and stripping away the unnecessary background around it. Figure 6 shows this process: YOLO detects the cheque fields, and the resulting bounding box coordinates, x1, y1, x2, y2, are used to crop the signature region for verification.

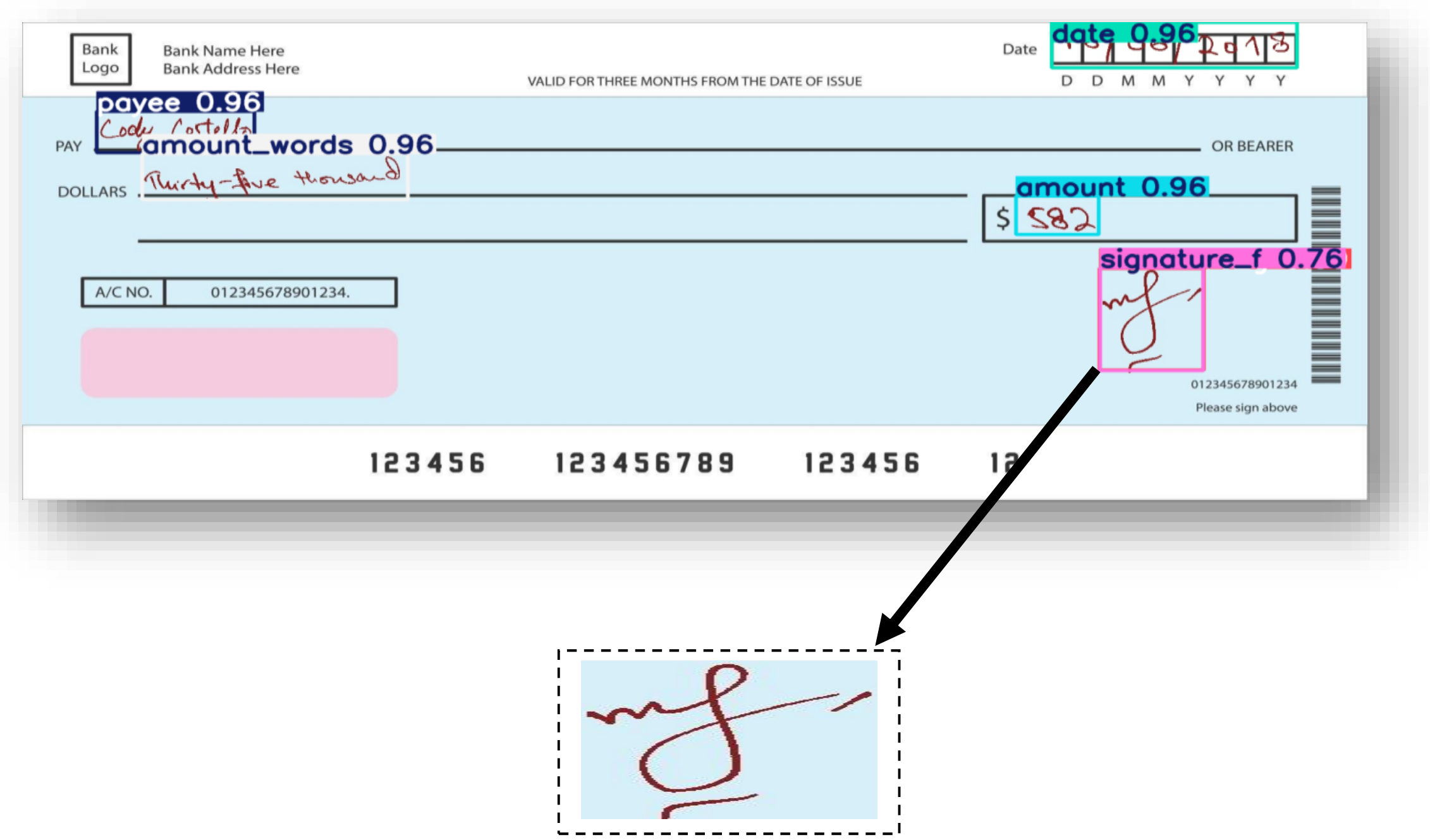

Figure 6**:** Signature Region Isolation. YOLO detects cheque fields, and the signature bounding box (x1,y1,x2,y2) is used to crop the signature region for subsequent verification.

After cropping, the signatures went through further processing and augmentation, including randomised ink colour changes, distributed roughly as black at 20%, dark grey at 20 percent, dark blue at 30 percent, red at 20 percent, and green at 10 percent. This prevents the model from associating authenticity with any particular ink colour, making it more robust overall. Annotations for the cheque components are provided in COCO format, with each cheque image carrying bounding boxes for several elements: signature, both genuine and forged, date, payee, legal amount, and courtesy amount.

## 7.3 Synthetic Cheque Generation with Layout Variation

The dataset also includes synthetic cheque images generated from ten different cheque templates, which differ in layout, background design, and field placement, so layout variation ends up being a core part of the dataset itself. To generate a cheque, the process randomly picks a template, pulls a signature sample from the corresponding sheet, and fills in synthetic values for fields like date, amount, and payee. The chosen signature is then randomly scaled, shifted, and blended into the signature region of that template, which keeps the model from ever learning to depend on a fixed position. This is really the point of using multiple layouts; it forces the YOLO detection model to learn what cheque components actually look like rather than memorising where they sit. Figure 7 illustrates this variation across the different layouts.

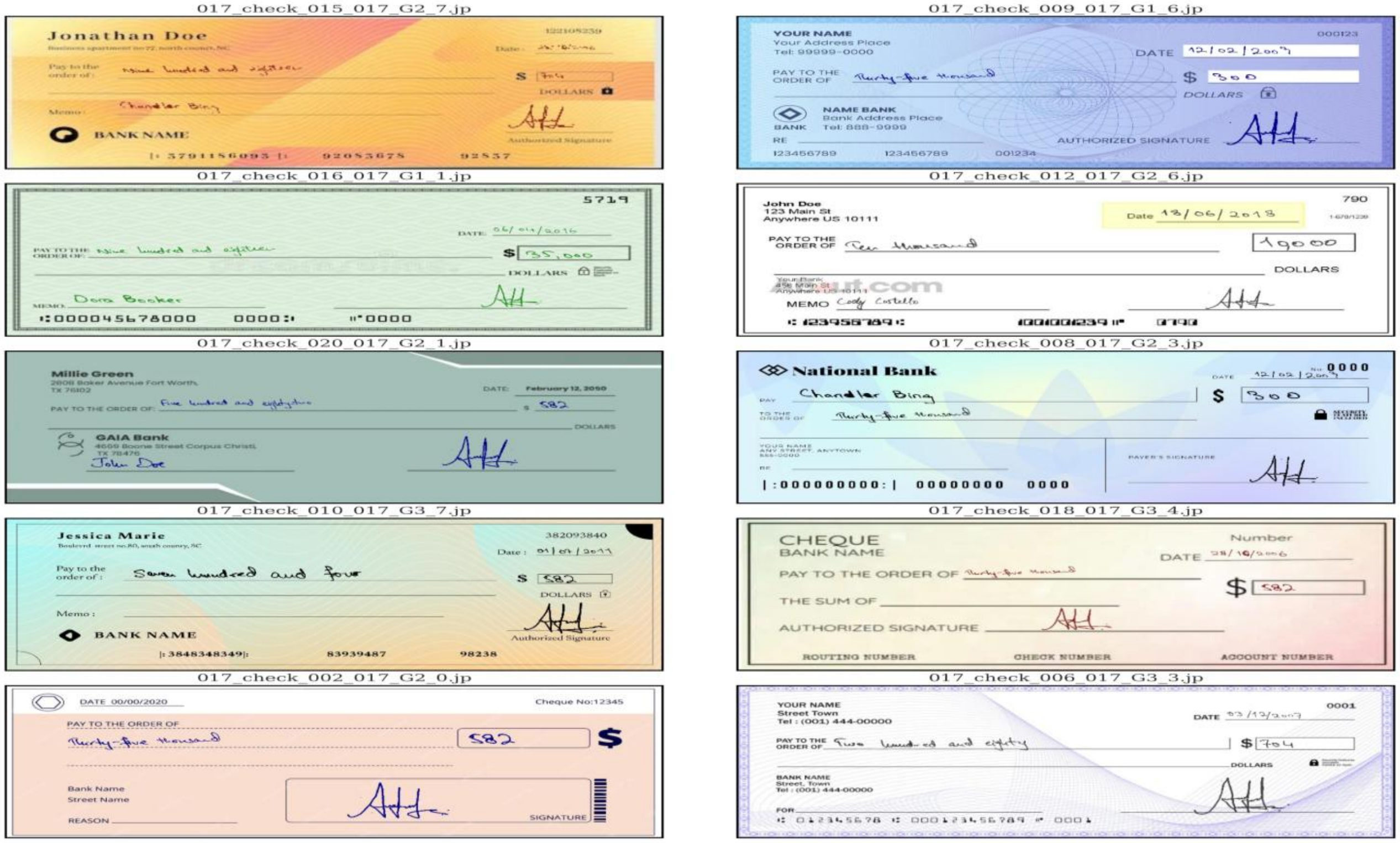

Figure 7**:** Cheque Images from Different Layouts Showing Field Variation

as coming from the forged signature sheet, and 3 is the index of that specific signature on the sheet. Each signature sheet, whether it's G1, G2, or F1, holds eight signatures indexed 0 through 7, and during generation, the script picks one at random and embeds it into one of the ten cheque templates. This naming scheme is what keeps every synthetic cheque image traceable back to its original signature sheet.

## 7.5 Dataset Size and Official Split

The released SSBI dataset has 4,360 synthetic cheque images total, already split into training and validation sets by the original authors. Training has 3,360 images, made up of 2,352 genuine signatures and 1,008 forged ones, while validation has 1,000 images, split into 700 genuine and 300 forged. That imbalance is intentional, not an artefact, since it reflects how things actually look in banking, where genuine signatures far outnumber forged ones in practice. Every cheque image comes with bounding box annotations for the major components in COCO .json format, and for training YOLOv11, we converted these into YOLO .txt format, so they could be used directly without any manual reannotation.

## 7.6 Person-wise Signature Distribution

The SSBI dataset contains signatures from multiple individuals, but not everyone has the same mix of genuine and forged samples. Table 1 breaks this down by person and shows that the dataset includes 19 individuals, with person 002 missing. A handful of individuals, specifically 000, 004, 016, 017, 018, and 019, have only genuine signatures and no forged samples. Since supervised binary classification for signature verification requires both classes, these individuals cannot be used directly for writer-dependent verification training. Therefore, only the 12 individuals with both genuine and forged signatures were selected for further analysis.

## 7.7 Filtered Subset for Writer-Dependent Verification

For the verification stage, we selected twelve individuals who had both genuine and forged samples, so the binary classification task would have balanced data to learn from. This filtered subset is shown in Table. 2. Each of these twelve has 160 genuine signatures and 80 forged ones, for 240 samples per person. This selection keeps things consistent across the board: every individual has both classes, the forged count is the same for everyone, and the dataset stays structured and balanced for binary classification.

Table 1. Person-wise Distribution of Signatures in the Dataset

| Person | Genuine | Forged | Total |
| --- | --- | --- | --- |
| **000** | 160 | 0 | 160 |
| **001** | 160 | 80 | 240 |
| **003** | 160 | 80 | 240 |
| **004** | 160 | 0 | 160 |
| **005** | 160 | 80 | 240 |
| **006** | 160 | 80 | 240 |
| **007** | 160 | 80 | 240 |
| **008** | 160 | 80 | 240 |
| **009** | 160 | 80 | 240 |
| **010** | 160 | 80 | 240 |
| **011** | 160 | 80 | 240 |
| **012** | 160 | 80 | 240 |
| **013** | 160 | 80 | 240 |
| **014** | 160 | 80 | 240 |
| **015** | 160 | 40 | 200 |
| **016** | 240 | 0 | 240 |
| **017** | 240 | 0 | 240 |
| **018** | 240 | 0 | 240 |
| **019** | 240 | 0 | 240 |

Table 2. Filtered Twelve-Person Subset Used for Verification

| Person | Genuine | Forged | Total |
| --- | --- | --- | --- |
| **001** | 160 | 80 | 240 |
| **003** | 160 | 80 | 240 |
| **005** | 160 | 80 | 240 |
| **006** | 160 | 80 | 240 |
| **007** | 160 | 80 | 240 |
| **008** | 160 | 80 | 240 |
| **009** | 160 | 80 | 240 |
| **010** | 160 | 80 | 240 |
| **011** | 160 | 80 | 240 |
| **012** | 160 | 80 | 240 |
| **013** | 160 | 80 | 240 |
| **014** | 160 | 80 | 240 |

## 7.8 Overall Dataset Size for Verification

Across those twelve filtered individuals, the verification model ends up trained on 1,920 genuine signatures and 960 forged ones, 2,880 samples in total, keeping a 2-to-1 ratio between genuine and forged that mirrors real banking, where legitimate transactions naturally outnumber fraudulent ones. The dataset's naming convention makes it straightforward to filter by person ID and authenticity type, which keeps everything traceable and supports a controlled setup for the experiments.

# 8. Results and Discussion

This section evaluates the proposed cheque signature verification framework in full, covering detection robustness, classification performance, a comparison against other models, metric learning analysis, and an explainability assessment using gradient based visualization.

## 8.1 Detection Robustness and YOLO Performance

The first stage of the framework is about reliably detecting cheque fields, using a YOLO based object detection model. Because cheque layouts vary from template to template, the model has to generalise past any fixed field positions. For this, we use 4,360 cheque images annotated in COCO format and converted to YOLO format, split into 3,270 training images and 1,090 validation images. Detection covers six classes: signature_g, signature_f, payee, date, amount, and amount_words. We use multi-class labelling here so the model picks up on the cheque's overall structure rather than fixating only on the signature region. The YOLO model trains for 30 epochs starting from pretrained weights, and over that time both box loss and classification loss drop steadily, a sign of stable convergence with no instability or overfitting along the way. Final validation performance is reported in Table. 3.

Table 3. Validation Performance Metrics of YOLO Model

| Metric | Value |
| --- | --- |
| **Precision** | 0.996 |
| **Recall** | 0.999 |
| **mAP@50** | 0.995 |
| **mAP@50–95** | 0.988 |

Recall matters a lot here, since missing a signature region would throw off the verification stage right after it. The near-perfect recall we see suggests the detector rarely failed to localise the cheque fields.

Table. 4 breaks down detection performance class by class on the validation set, and every class shows high precision and recall, with mAP@50 values sitting close to 1.0. Both signature classes, signature_g and signature_f, come out strong, with bounding boxes that tightly enclose the strokes without pulling in extra background. That's a meaningful result given the dataset spans ten different cheque layouts, which rules out the model just relying on fixed positions, and the consistency across validation samples backs this up, suggesting the model has genuinely learned what these fields look like rather than memorising where they sit. The mAP@50 to 95 value of 0.988 adds to this, showing the bounding boxes stay accurate across a range of IoU thresholds rather than just clearing a low bar.

Taken together, the detection stage holds up well across layout variation, localises accurately, keeps strong recall for the signature classes, and isolates the signature region reliably, which means the classification stage downstream gets clean, consistent input to work with.

Table 4. Per-Class Validation Performance of YOLO Model

| Class | Precision | Recall | mAP@50 |
| --- | --- | --- | --- |
| **Amount** | 0.995 | 0.998 | 0.995 |
| **Amount_words** | 0.994 | 0.997 | 0.994 |
| **Date** | 0.996 | 0.998 | 0.995 |
| **Payee** | 0.994 | 0.997 | 0.994 |
| **Signature_f** | 0.992 | 0.996 | 0.994 |
| **Signature_g** | 0.998 | 0.999 | 0.995 |

## 8.2 Signature Verification Performance

The main verification model is a fine-tuned ResNet50 trained under the writer-dependent protocol, using the twelve selected individuals and their 2,880 signature samples, 1,920 genuine and 960 forged. This is split with stratified sampling per person and per label to keep representation balanced, as summarized in Table. 5, and the split preserves the 2 to 1 genuine to forged ratio while making sure every signer shows up in both training and test data.

Table 5. Stratified Distribution of Dataset into Training and Test Sets

| Category | Genuine | Forged | Total |
| --- | --- | --- | --- |
| **Training Set** | 1,536 | 768 | 2,304 |
| **Test Set** | 384 | 192 | 576 |
| Grand Total | **1,920** | **960** | **2,880** |

On the test set, the model reaches an accuracy of 0.9948, precision of 0.9922, recall of 1.0000, F1 score of 0.9961, and AUC of 0.9990, which together point to strong discrimination between genuine and forged signatures. The confusion matrix in Table. 6 tells a similar story: every forged signature was caught correctly, with none slipping through as genuine, though three genuine signatures were misclassified as forged. That pattern, no false acceptances but a small number of false rejections, is exactly what you want from a security standpoint, since accepting a forged signature is the far more costly mistake in banking, where doing so is a serious security risk. The model avoided that entirely on the test set. The three false rejections likely come down to some genuine samples showing more natural variation than others, but this barely dents overall performance given how high the AUC is, 0.9990, which reflects strong separability between the two classes regardless.

Table 6. Confusion Matrix for Signature Verification on Test Dataset

| | Predicted Genuine | Predicted Forged |
|---|---|---|
| True Genuine | 191 (TN) | **3 (FP)** |
| True Forged | 0 (FN) | 382 (TP) |

Altogether, these results suggest the fine-tuned ResNet50 is genuinely picking up on structural stroke patterns and telling genuine from forged apart under the writer-dependent setup, and the verification stage as a whole proves reliable and strongly discriminative once combined with the detection pipeline before it.

## 8.3 Comparative Performance Analysis

To evaluate model performance systematically, we ran experiments under two settings:

1. Direct classification using ImageNet and VGGFace2-pretrained models
2. Metric learning using Triplet Loss with embedding-based classifiers

All experiments ran under the same writer dependent conditions, using the twelve person subset throughout.

### 8.3.1 Direct Classification Model Comparison

To compare backbone architectures, we tested several pretrained models under identical training conditions, evaluating both ImageNet- and Vggface2-pretrained options, along with a transformer-based architecture, to determine which best distinguished genuine from forged signatures using direct binary classification [24, 26, 37]. Table. 7 summarises the final comparison.

Table 7. Comparative Performance of Deep Learning Models Using Standard Evaluation Metrics

| Model (Pretrained Dataset) | Accuracy | Precision | Recall | F1-score | ROC-AUC |
| --- | --- | --- | --- | --- | --- |
| **ViT-B/16 (ImageNet)** | 0.9792 | 0.9721 | **0.9974** | 0.9846 | 0.9979 |
| **ResNet50 (ImageNet)** | **0.9948** | **0.9922** | **1.0000** | **0.9961** | **0.9990** |
| **VGG16 (ImageNet)** | 0.9861 | 0.9921 | 0.9870 | 0.9896 | 0.9979 |
| **Inception v3 (ImageNet)** | 0.8767 | 0.9173 | 0.8958 | 0.9065 | 0.9439 |
| **InceptionResNet (VGGFace2)** | 0.9809 | 0.9844 | 0.9870 | 0.9857 | 0.9943 |

ResNet50 with ImageNet initialisation came out on top overall, reaching an accuracy of 0.9948, precision of 0.9922, recall of 1.0, and ROC-AUC of 0.9990. Its perfect recall means it never missed a forged sample, catching every forgery in the test set, and the separability between genuine and forged classes was strong across the board. VGG16 was close behind, with balanced metrics overall, though its recall came in a bit lower at 0.9870. Inception v3 lagged noticeably, with accuracy around 0.8767 and ROC AUC of 0.9439, well behind the other models. InceptionResNet, using VGGFace2 weights, posted competitive numbers but still fell short of ResNet50. The Vision Transformer, ViT B/16 [47], stood out for its recall of 0.9974, meaning false negatives were nearly nonexistent, which matters in fraud detection, where letting a forged signature slip through tends to be worse than raising an unnecessary alert. Its ROC AUC of 0.9979 came close to ResNet50's, though its accuracy of 0.9792 stayed a bit lower overall. One practical difference between the two is size: ViT B/16 runs about 86 million parameters against ResNet50's 25.6 million, which makes ResNet50 the easier of the two to deploy. Even so, ViT's ability to model global relationships across the image is a different kind of strength, one that can matter in sensitive detection contexts where broader context plays a role.

On the whole, ResNet50 remains the strongest general performer here, driven by its accuracy, steady recall, explainability, and lower computational cost, while ViT B/16 offers a useful alternative in situations where recall is the priority and minimising false negatives matters most.

### 8.3.2 Metric Learning with Triplet Loss

Alongside direct classification, we also implemented a metric learning approach using triplet loss [11, 14, 35], which learns embedding representations rather than predicting class labels directly [13, 30, 31]. Training happens in stages, starting with triplet construction, where each sample pairs an anchor, a genuine signature, with a positive sample, another genuine signature, and a negative sample, a forged one. Triplets are generated dynamically during training, pulling anchor positive pairs closer together while pushing anchor negative pairs further apart. We use a modified VGG16 as the embedding network [8], where the convolutional layers act as a feature extractor, followed by global average pooling and a fully connected layer producing 512-dimensional embeddings, a design that cuts down the parameter count compared to standard VGG16 classification. The network trains with TripletMarginLoss, a margin of 1.0, and Euclidean distance ($p=2$), using Adam at a learning rate of 1e-4 for 10 epochs. Once trained, the model extracts feature vectors for all training and validation samples, capturing signature-specific structural patterns in the learned feature space, and those embeddings are then fed into several classifiers: SVM with an RBF kernel, MLP, Random Forest, and XGBoost [14]. Table. 8 summarises how each embedding model and classifier combination performed.

Table 8. Performance Comparison of Embedding Models with Machine Learning Classifiers

| Embedding Model | Classifier | Accuracy | Precision | Recall | F1-Score | AUC |
| --- | --- | --- | --- | --- | --- | --- |
| **VGG16 (ImageNet)** | SVM | 0.9913 | 0.9871 | 1.0000 | 0.9935 | 0.9998 |
| | **MLP** | **0.9965** | **0.9948** | **1.0000** | **0.9974** | **1.0000** |
| | Random Forest | 0.9931 | 0.9922 | 0.9974 | 0.9948 | 0.9998 |
| | XGBoost | 0.9931 | 0.9974 | 0.9922 | 0.9948 | 0.9995 |
| **ResNet50 (ImageNet)** | SVM | 0.9688 | 0.9598 | 0.9948 | 0.9770 | 0.9988 |
| | MLP | 0.9896 | 0.9871 | 0.9974 | 0.9922 | 0.9994 |
| | Random Forest | 0.9688 | 0.9598 | 0.9948 | 0.9770 | 0.9981 |
| | XGBoost | 0.9757 | 0.9672 | 0.9974 | 0.9821 | 0.9983 |
| **InceptionResNetV2 (ImageNet)** | SVM | 0.9236 | 0.9126 | 0.9792 | 0.9447 | 0.9568 |
| | MLP | 0.9306 | 0.9410 | 0.9557 | 0.9483 | 0.9796 |
| | Random Forest | 0.9063 | 0.8892 | 0.9818 | 0.9332 | 0.9634 |
| | XGBoost | 0.9149 | 0.8998 | 0.9818 | 0.9390 | 0.9734 |
| **InceptionResNet (VGGFace2)** | SVM | 0.9531 | 0.9496 | 0.9818 | 0.9654 | 0.9931 |
| | MLP | 0.9844 | 0.9921 | 0.9844 | 0.9882 | 0.9989 |
| | Random Forest | 0.9618 | 0.9665 | 0.9766 | 0.9715 | 0.9926 |
| | XGBoost | 0.9809 | 0.9794 | 0.9922 | 0.9858 | 0.9939 |

The embedding-based classifiers achieve very high AUC values overall, indicating strong feature separability. Among the embedding models, VGG16 paired with MLP gives the best results, with ResNet50 also performing well across classifiers, while the Inception-based models trail behind. Across every embedding model, MLP consistently comes out on top, followed by XGBoost and SVM, with Random Forest a bit further behind. Even so, the triplet loss framework as a whole still falls slightly short of direct

ResNet50 classification. More significantly, embedding-based approaches work with feature vectors that don't support spatial explainability, whereas direct classification with the Imagenet-pretrained ResNet50 supports Grad CAM++ visualisation, giving a clear view of which regions actually drove the decision. It does this with a more efficient architecture and fewer parameters than the embedding-based pipelines need. So while metric learning does produce strong embeddings, direct classification fits this work better overall, thanks to its better optimisation, lower complexity, and compatibility with the explainability requirements banking applications demand.

## 8.4 Overall Comparative Discussion and Error Analysis

Across all the approaches we tested, direct classification with the ImageNet pretrained ResNet50 comes out ahead overall. Triplet loss-based metric learning produces strong embedding separability, reflected in its high AUC values, but its classification accuracy lands a bit lower. VGGFace2 pretraining doesn't add anything useful here, which suggests features learned from general image datasets actually transfer better to signature verification than features tuned specifically for faces. Residual architectures also consistently beat out other convolutional models, which confirms they're good at picking up stroke-level patterns in signatures [33].

From a practical standpoint, direct classification is the better fit for this work, mainly because it supports Grad CAM++-based explainability, letting us visualise which regions actually shaped the model's decision, something that matters for transparency in banking systems. ResNet50 also strikes a good balance between performance and computational cost. As for the errors we did see, three genuine signatures were classified as forged, likely due to some combination of natural variation between a person's own signatures, minor stroke discontinuities, slight cropping or scaling differences, or reduced stroke contrast. No forged signatures slipped through as genuine, which points to strong sensitivity to forgery patterns, an important outcome given that accepting a forged signature is the more serious security risk in banking. Overall, these errors are minimal and don't meaningfully affect performance, and the results together suggest the proposed framework is reliable, discriminates well between genuine and forged signatures, and is practically suited to real-world cheque verification.

## 8.5 Interpretability Analysis of ResNet50 Using Grad-CAM, Grad-CAM++, and EigenCAM

To understand how ResNet50 makes its decisions, we applied three explainability techniques, Grad CAM, Grad CAM++, and EigenCAM, to visualize which regions drove each prediction. Figure. 8(a) - 8(d) shows representative maps for genuine and forged signatures across several individuals. For genuine signatures, activation consistently centers on the main strokes: initial loops, intersections, curves, and terminal marks. In Persons 005, 009, 011, and 014, the strongest response falls on the central region where strokes overlap and pen movement grows more complex, suggesting the classifier keys on real handwriting structure. For forged signatures, attention stays on the signature but often shifts toward simplified strokes, altered intersections, or irregular patterns, as seen in Persons 001, 006, 007, and 010, where activation clusters around the signature's start and major crossing points. The three methods differ in style. Grad CAM gives a broad, smooth overview of the signature structure. Grad CAM++ localizes more tightly around stroke intersections and fine detail. EigenCAM captures overall spatial importance while suppressing background. All three, though, converge on the same regions. Activation rarely spills into the background, confirming the model bases predictions on handwriting itself, not surrounding texture, and supporting confidence that ResNet50 has learned genuinely relevant stroke features.

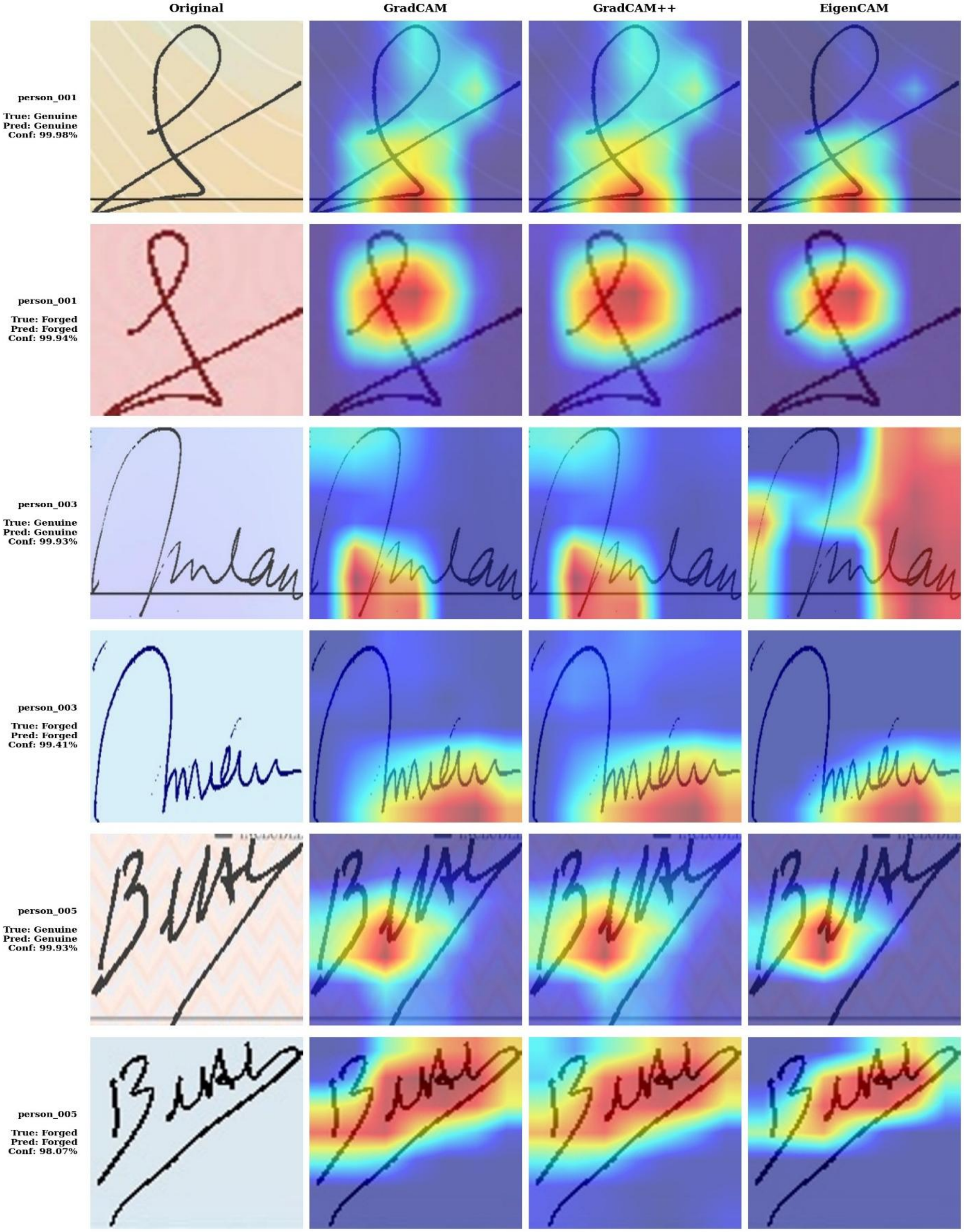

Figure 8(a). ResNet50 explainability maps for genuine and forged signatures of persons 001, 003, and 005.

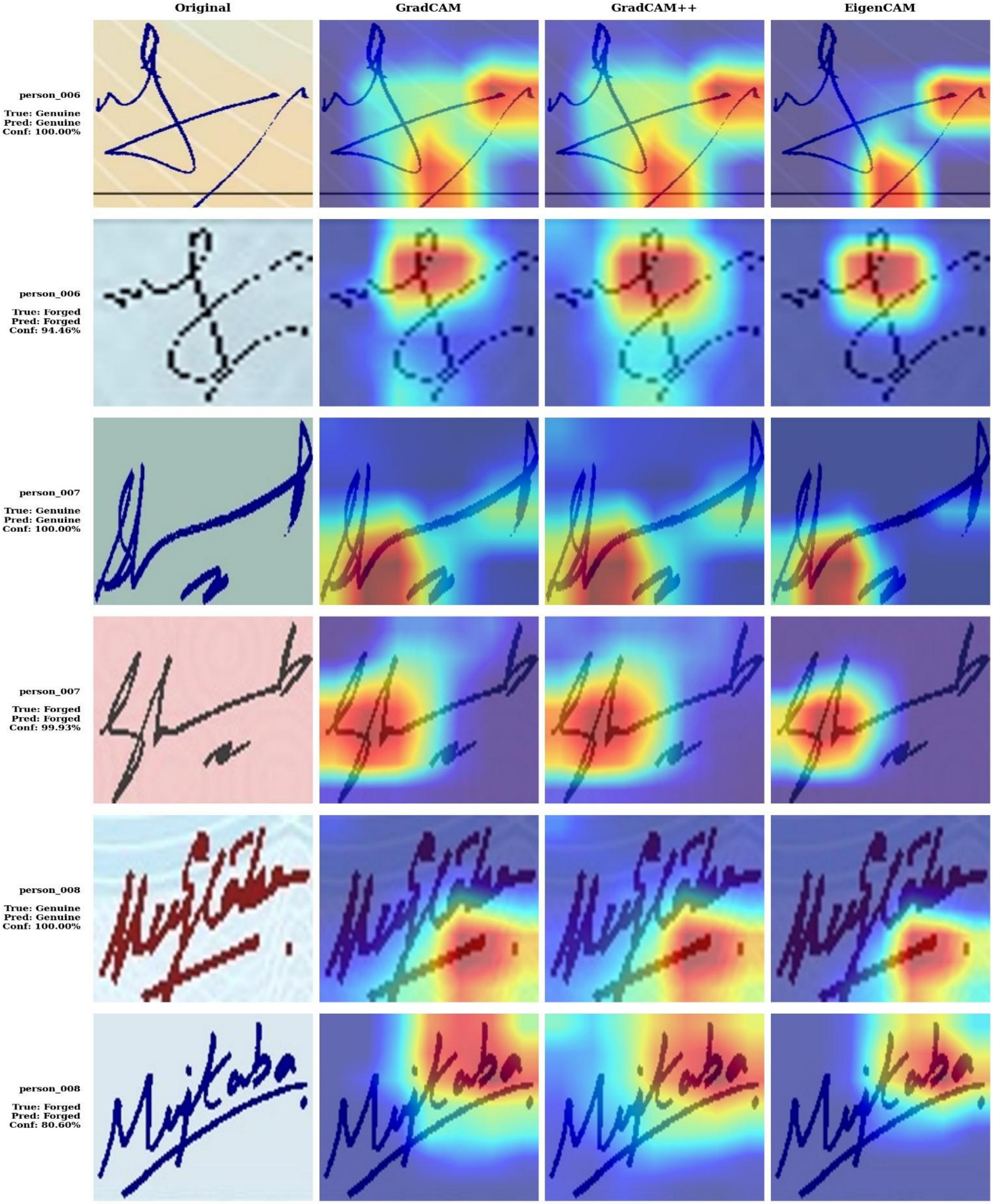

Figure 8(b). ResNet50 explainability maps for genuine and forged signatures of persons 006, 007, and 008.

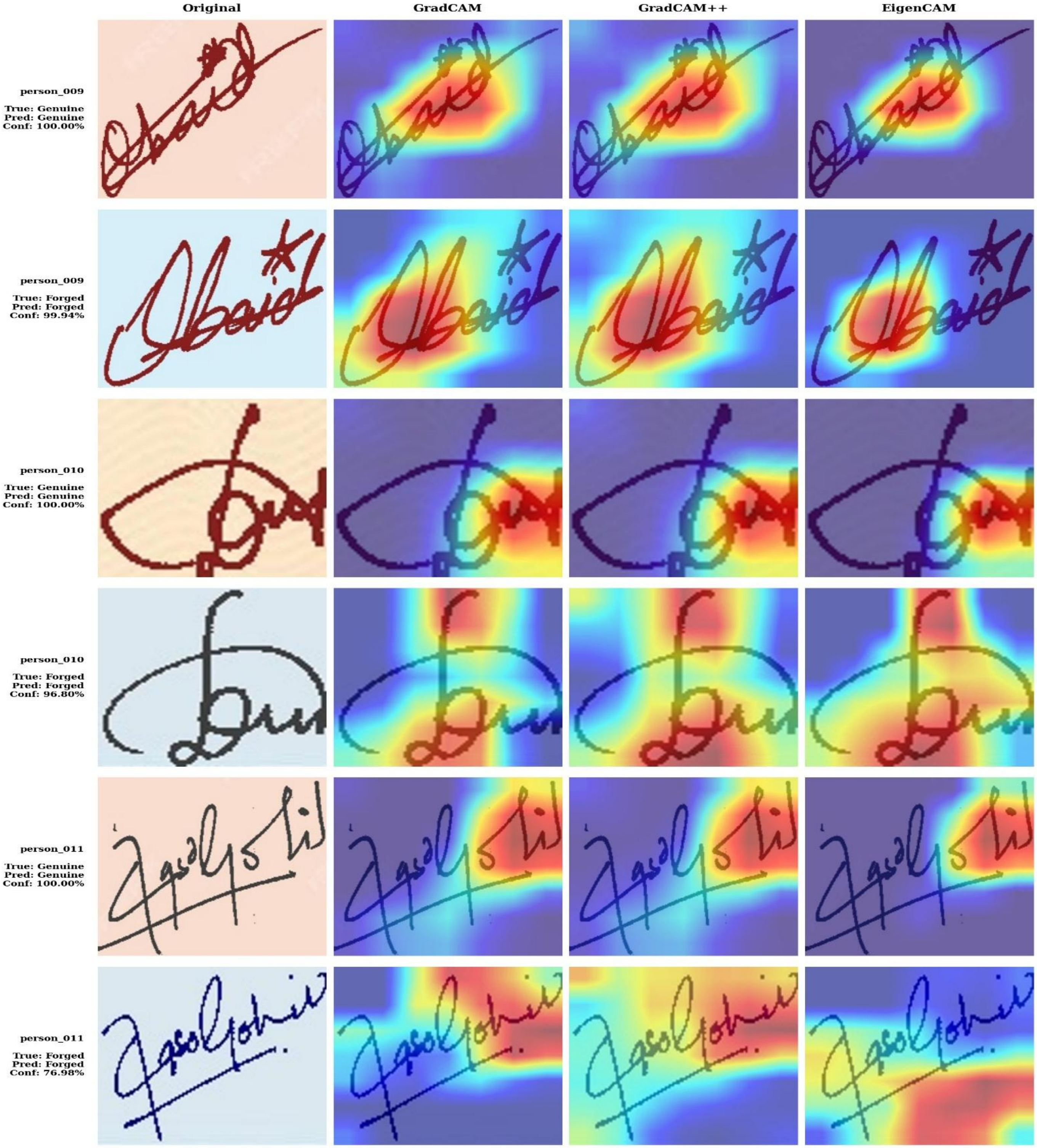

Figure 8(c). ResNet50 explainability maps for genuine and forged signatures of persons 009, 010, and 011.

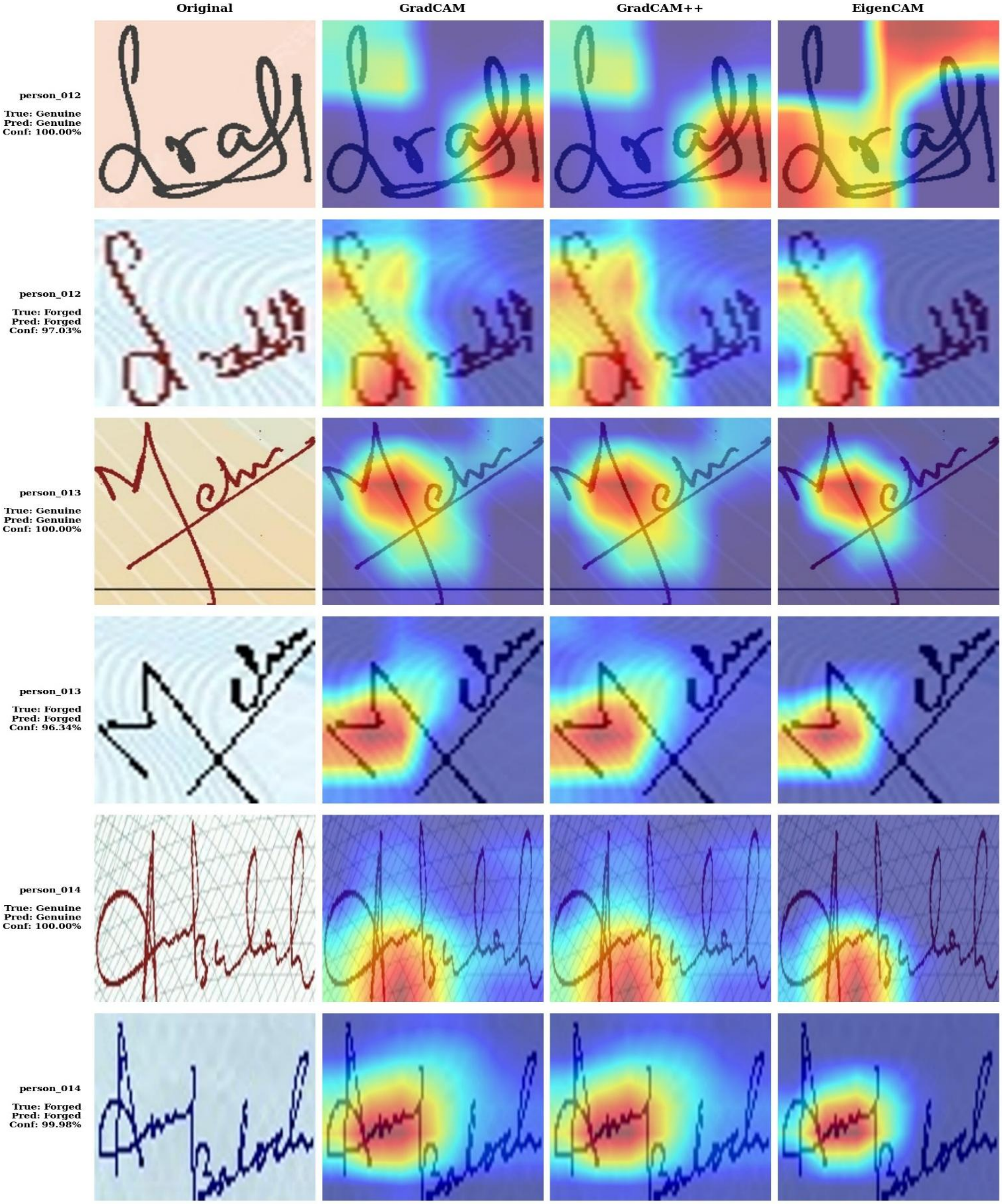

Figure 8(d). ResNet50 explainability maps for genuine and forged signatures of persons 012, 013, and 014.

## 8.6 Interpretability Analysis of VGG16 Using Grad-CAM, Grad-CAM++, and EigenCAM

To examine how VGG16 makes its decisions, we applied Grad CAM, Grad CAM++, and EigenCAM to visualize which regions drove classification of genuine and forged signatures. Figure. 9(a) - 9(d). shows representative maps across several individuals, with warmer colors marking stronger influence on the prediction. Across both genuine and forged samples, activation consistently follows the signature strokes, loops, curves, intersections, and terminal marks, rather than the background. For genuine signatures, Persons 009, 011, 012, and 014 show strong response around densely written, overlapping strokes, while Persons 005 and 007, with long continuous pen movements, show activation extending along the main writing trajectory. This suggests VGG16 captures both local detail and overall stroke continuity. For forged signatures, including Persons 001, 006, 008, 010, and 013, attention stays on the signature but concentrates on simplified strokes, altered endings, and crossing points, usually near the start of the writing.

The three methods complement each other: Grad CAM gives a broad view of the overall structure, Grad CAM++ localizes more tightly around key intersections, and EigenCAM highlights dominant regions while suppressing background. VGG16's maps are more diffuse than the tighter patterns typical of deeper residual networks, but attention still lands on genuine handwriting structure, supporting the model's reliability and interpretability.

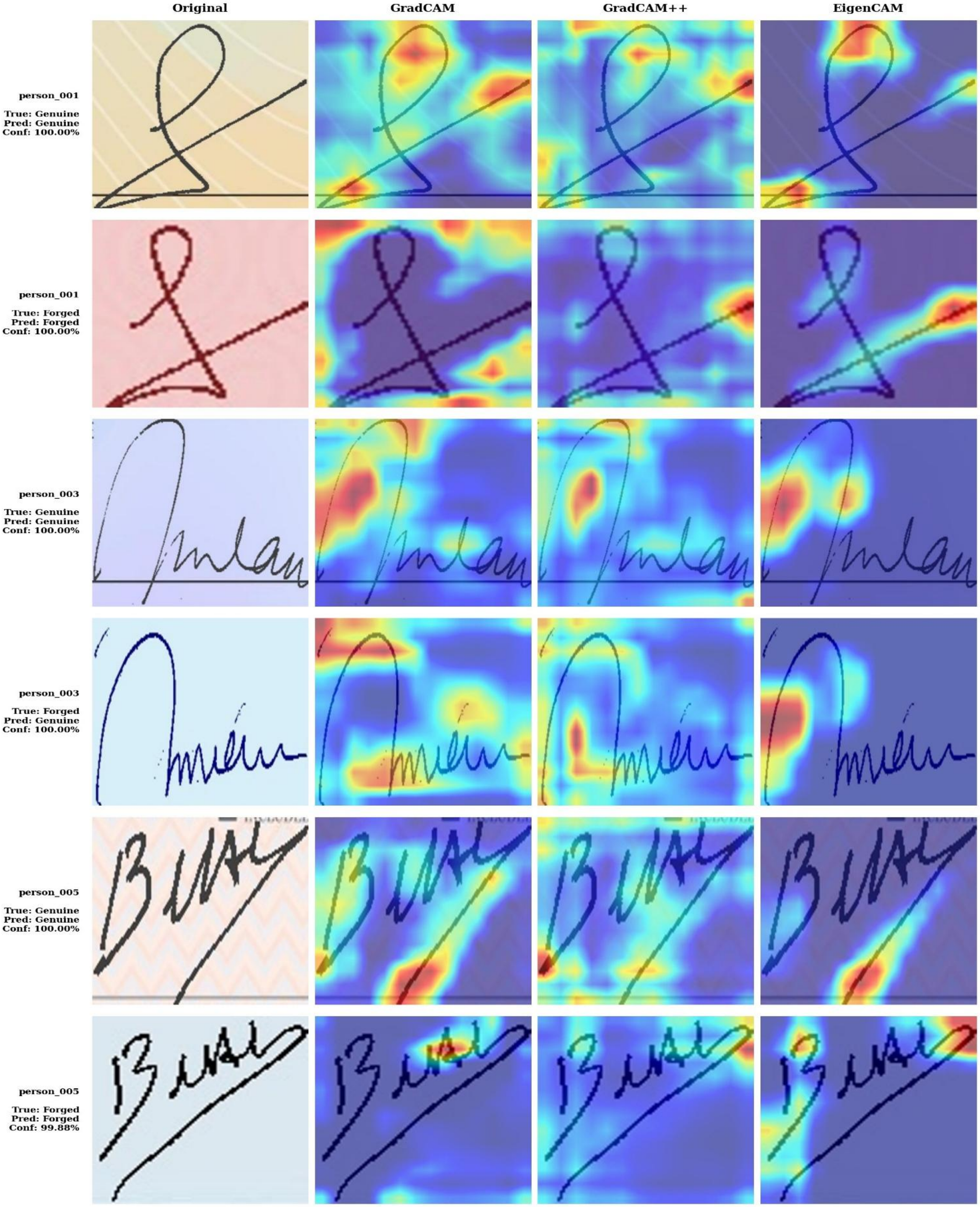

Figure 9(a). VGG16 explainability maps for genuine and forged signatures of persons 001, 003, and 005.

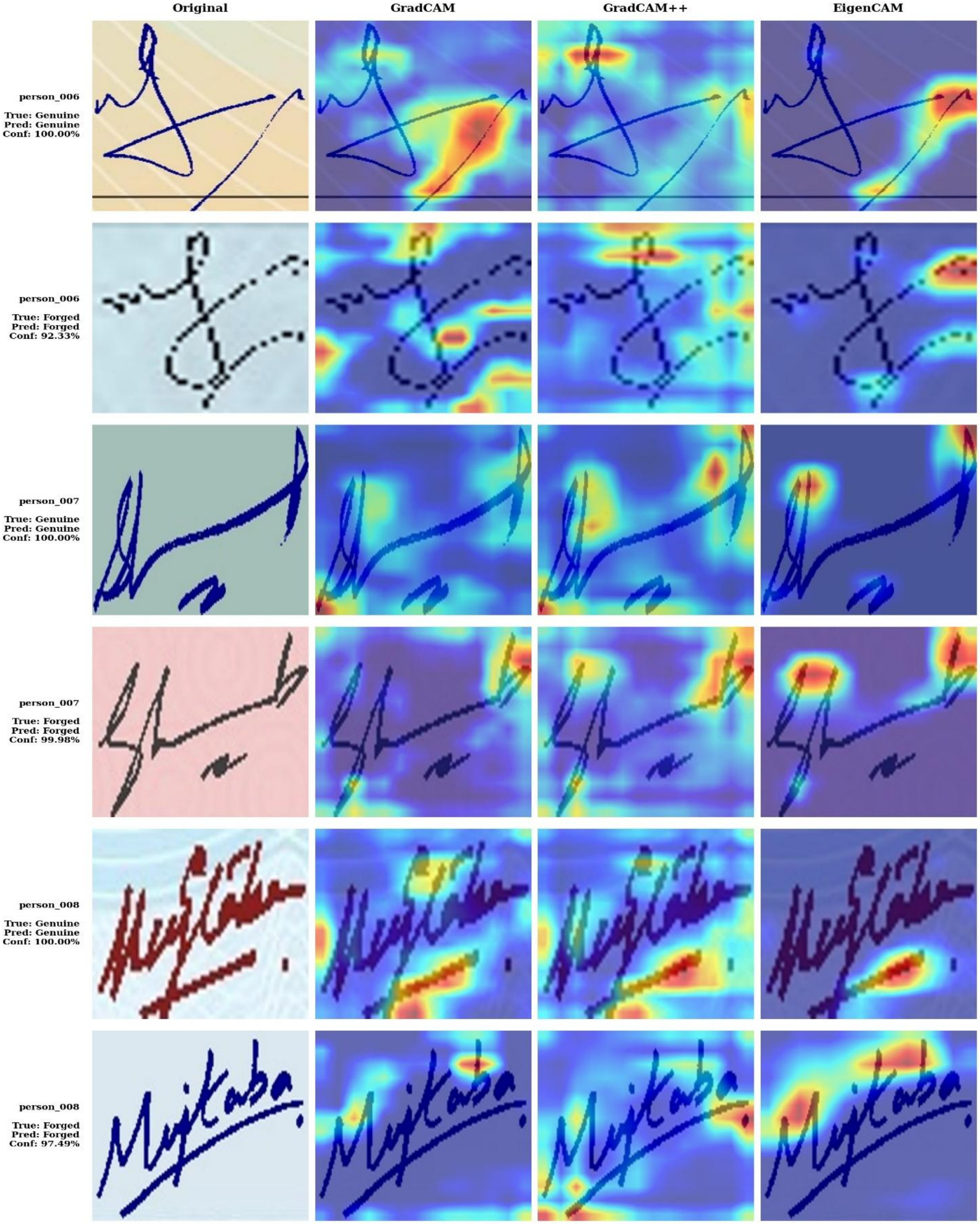

Figure 9(b). VGG16 explainability maps for genuine and forged signatures of persons 006, 007, and 008.

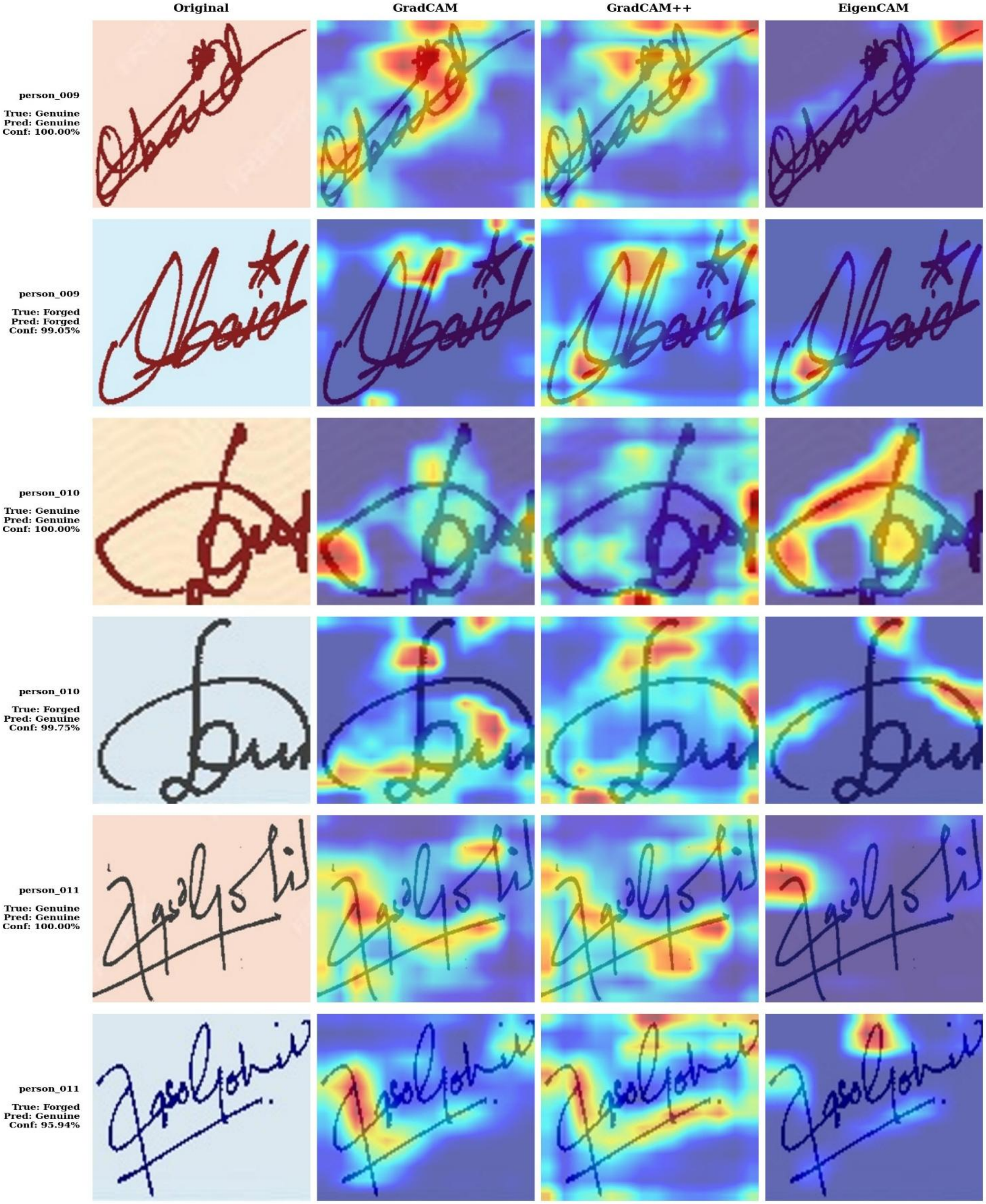

Figure 9(c). VGG16 explainability maps for genuine and forged signatures of persons 009, 010, and 011.

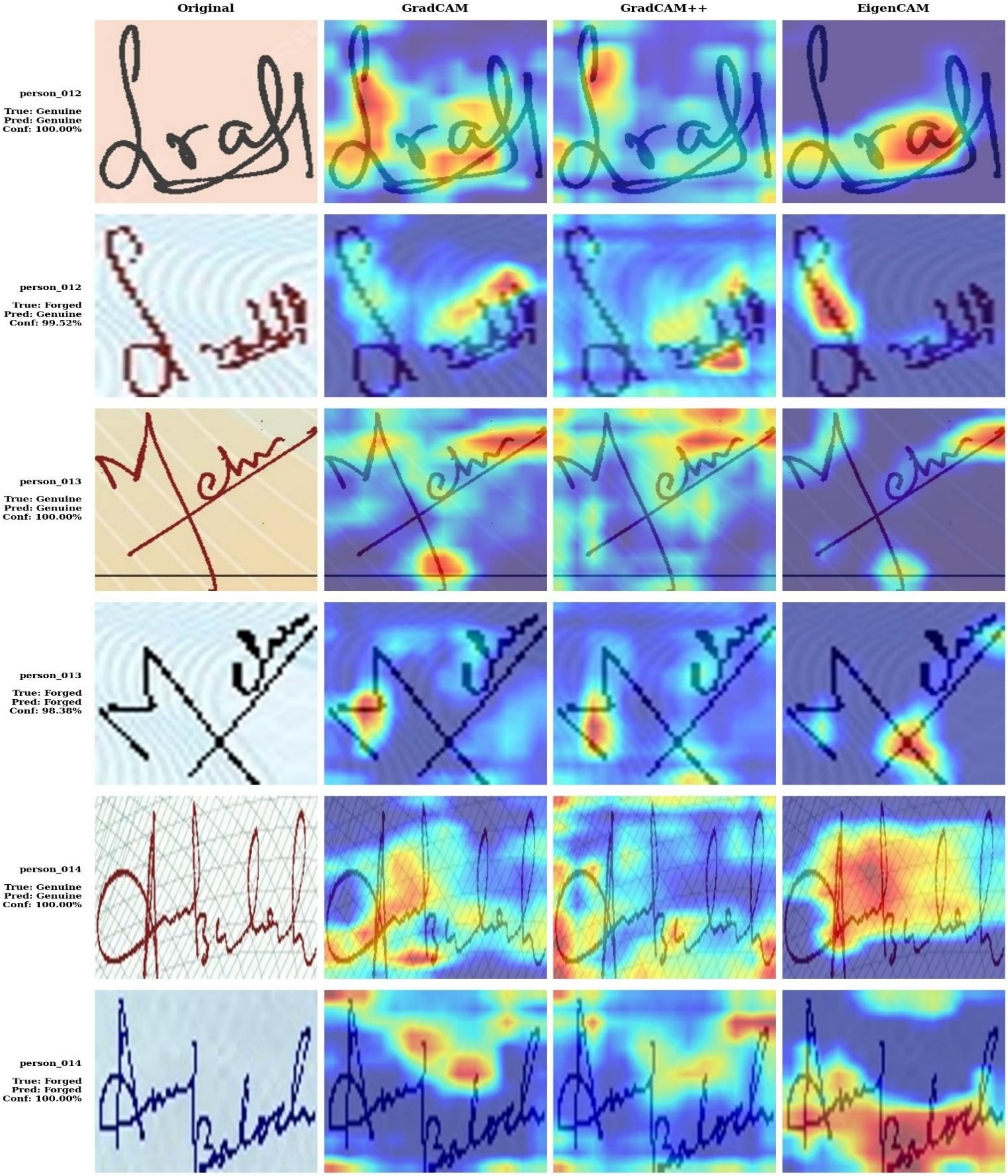

Figure 9(d). VGG16 explainability maps for genuine and forged signatures of persons 012, 013, and 014.

## 8.7 Interpretability Analysis of InceptionV3 Using Grad-CAM, Grad-CAM++, and EigenCAM

To improve transparency, we applied Grad CAM, Grad CAM++, and EigenCAM to InceptionV3, visualizing which regions drove classification of genuine and forged signatures. Figure. 10(a) - 10(d). shows representative maps across several individuals, highlighting the regions with greatest influence on each decision.

Across both genuine and forged samples, activation consistently follows the handwritten signature, pen trajectories, stroke intersections, curves, loops, and baseline structure, rather than the background. For genuine signatures, Persons 005, 008, 011, and 014 show activation extending along the central writing region where strokes overlap, while Persons 006 and 013, with long diagonal or horizontal strokes, show response spread along those major components. This suggests InceptionV3 captures both local detail and the signature's overall layout. For forged signatures, including Persons 001, 003, 007, 010, and 012, attention stays on the signature but shifts toward simplified strokes, altered continuity, and modified patterns, often near the start of the writing or long horizontal strokes.

The three methods offer complementary views: Grad CAM produces smooth maps covering the dominant structure, Grad CAM++ sharpens focus on key intersections, and EigenCAM yields compact regions around the most influential patterns. Notably, InceptionV3's activation often follows the full writing trajectory rather than isolated points, suggesting it weighs both global layout and local stroke detail, with background contributing little to predictions.

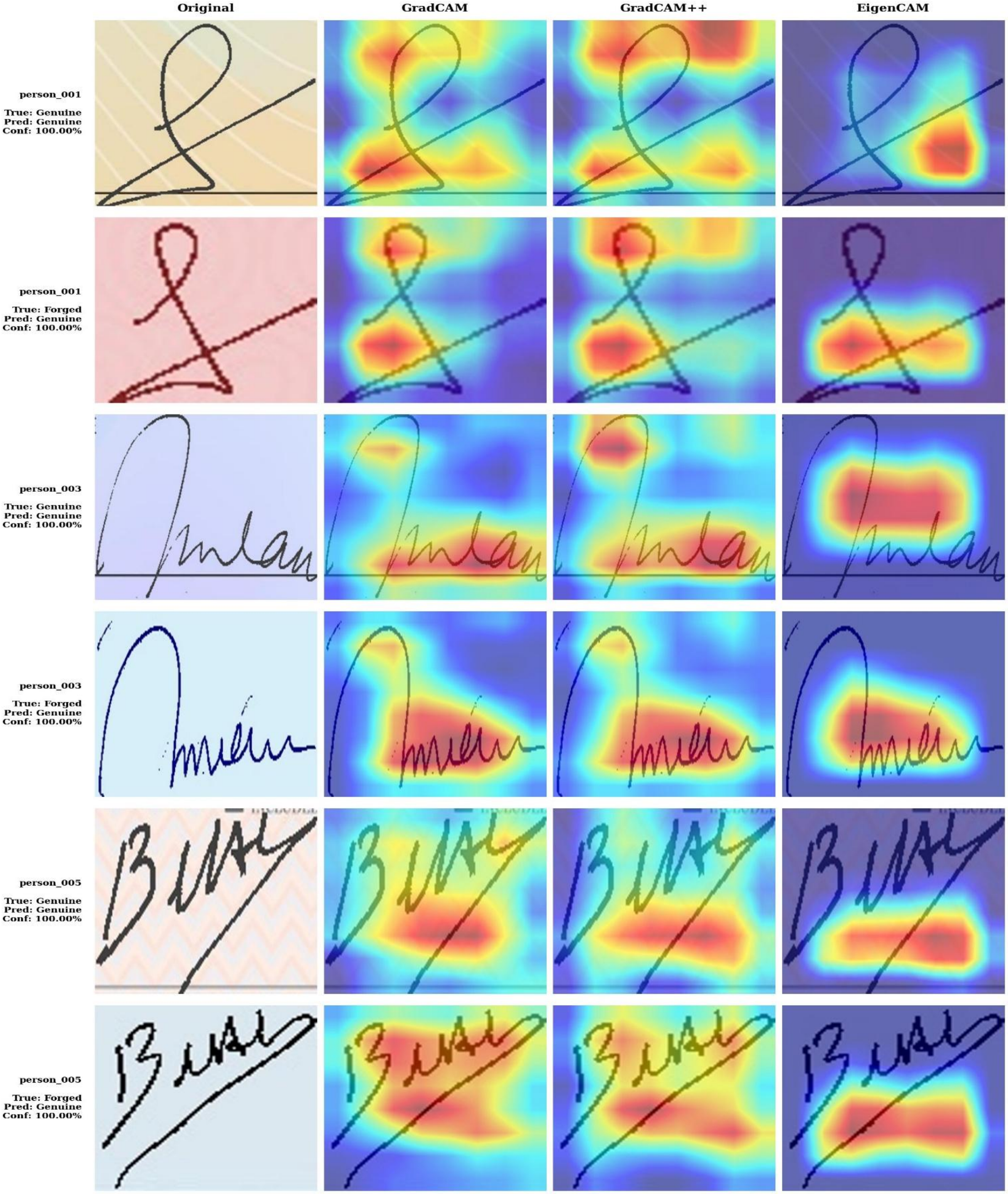

Figure 10(a). InceptionV3 explainability maps for genuine and forged signatures of persons 001, 003, and 005.

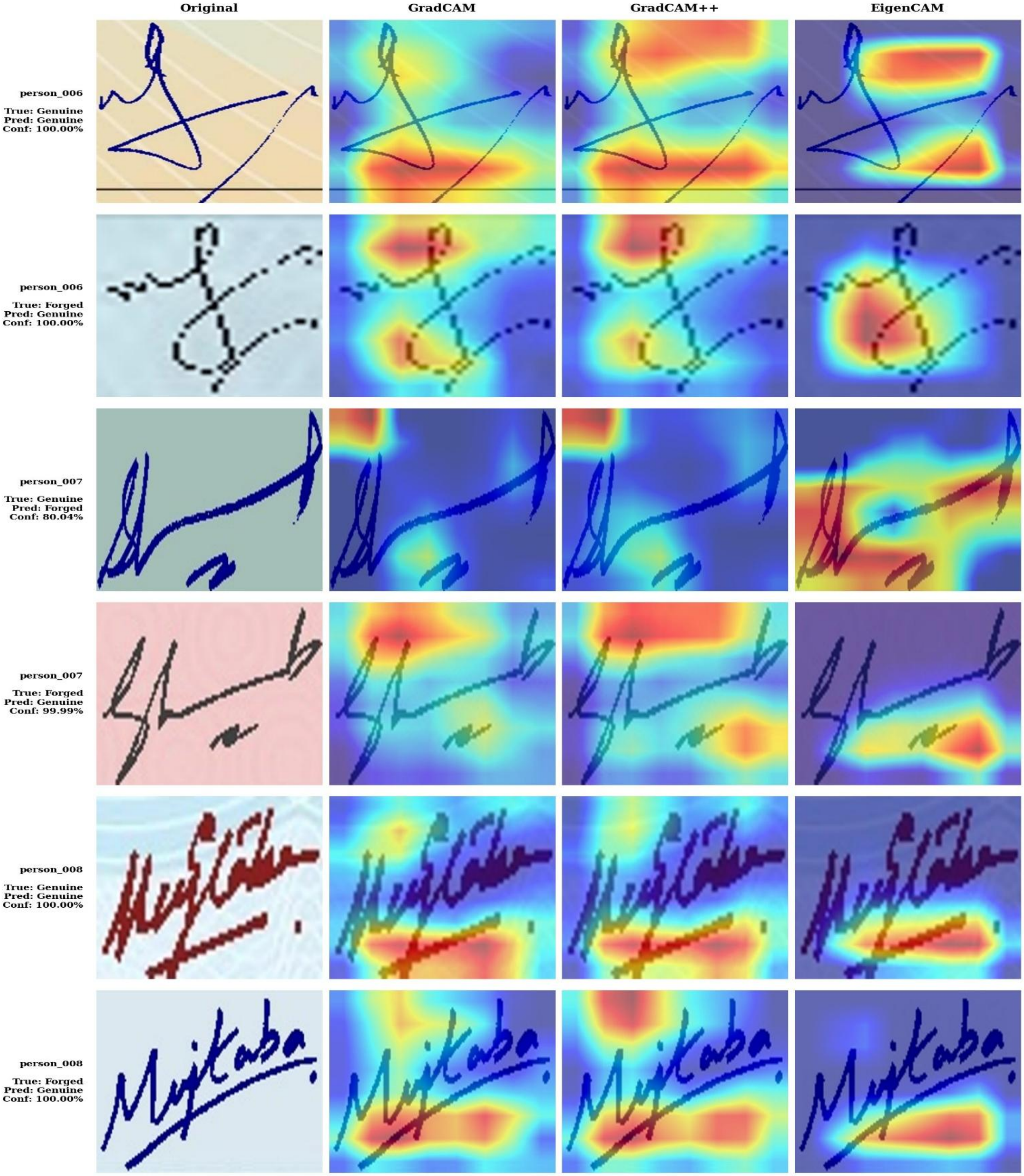

Figure 10(b). InceptionV3 explainability maps for genuine and forged signatures of persons 006, 007, and 008.

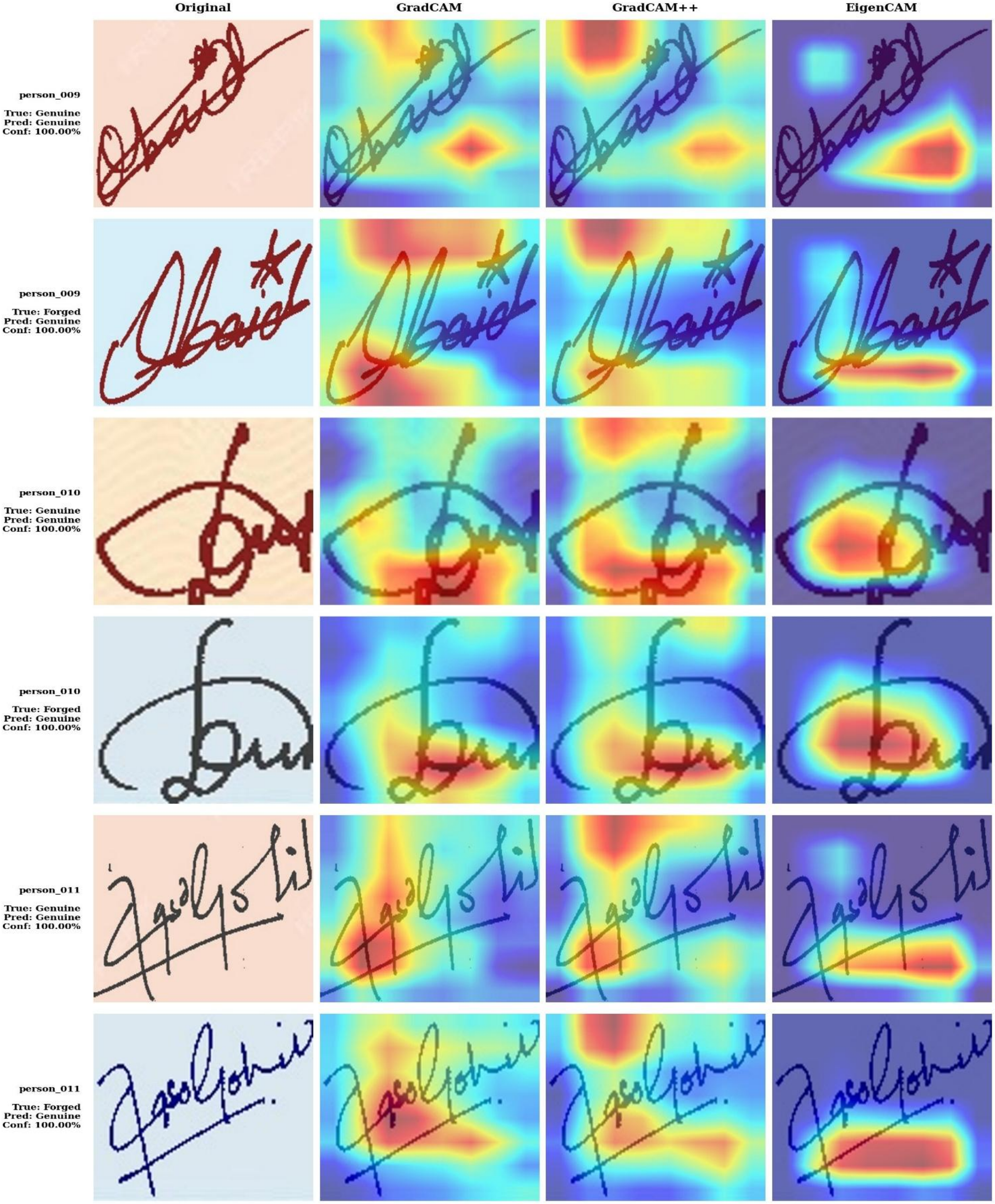

Figure 10(c). InceptionV3 explainability maps for genuine and forged signatures of persons 009, 010, and 011.

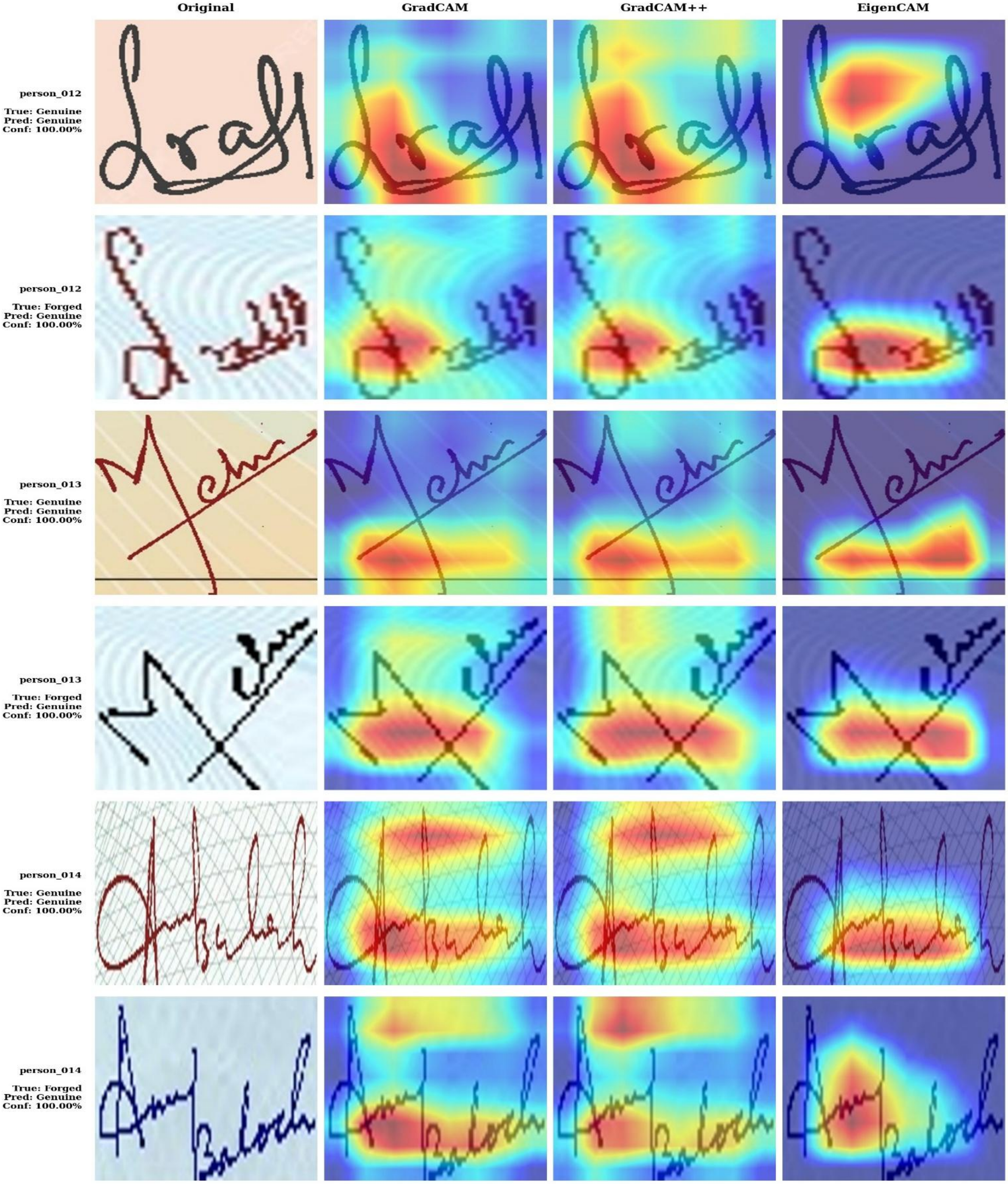

Figure 10(d). InceptionV3 explainability maps for genuine and forged signatures of persons 012, 013, and 014.

## 8.8 Interpretability Analysis of InceptionResNetV1 Using Grad-CAM, Grad-CAM++, and EigenCAM

To interpret the InceptionResNetV1 classifier, we applied Grad CAM, Grad CAM++, and EigenCAM to visualize which regions drove classification of genuine and forged signatures. Figure. 11(a) – 11(d). shows representative maps across several individuals.

The maps show consistent focus on meaningful handwriting, loops, intersections, curves, and pen trajectories, with little attention to background. For genuine signatures, Persons 003, 005, 008, 010, and 014 show strong response around overlapping central strokes, while Persons 001, 006, and 011, with long continuous strokes, show activation extending along the main writing path. For forged signatures, including Persons 001, 007, 009, 010, and 012, attention shifts toward modified strokes, simplified structures, or altered intersections, often near the initial writing region or major crossings. The three methods complement each other: Grad CAM gives smooth, broad coverage; Grad CAM++ sharpens focus around intersections and dense writing; EigenCAM produces compact regions while suppressing background. Despite stylistic differences, all three largely agree on which regions matter.

Notably, InceptionResNetV1's activation maps are more localized than those from VGG16 or InceptionV3, yet remain consistently aligned with the signature across writers and classes, pointing to stable feature extraction with limited reliance on background information.

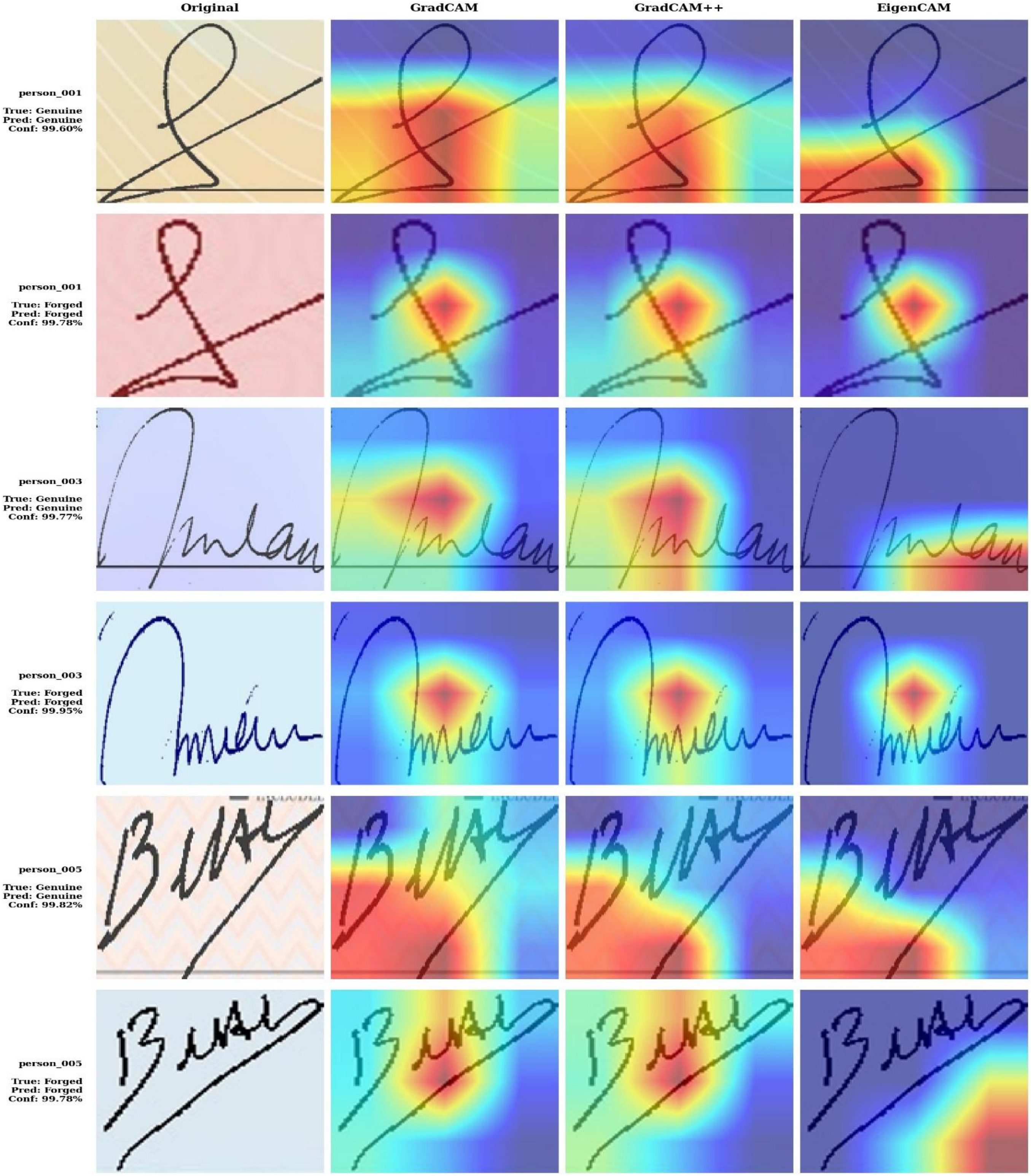

Figure 11(a). InceptionResnetV1 explainability maps for genuine and forged signatures of persons 001, 003, and 005.

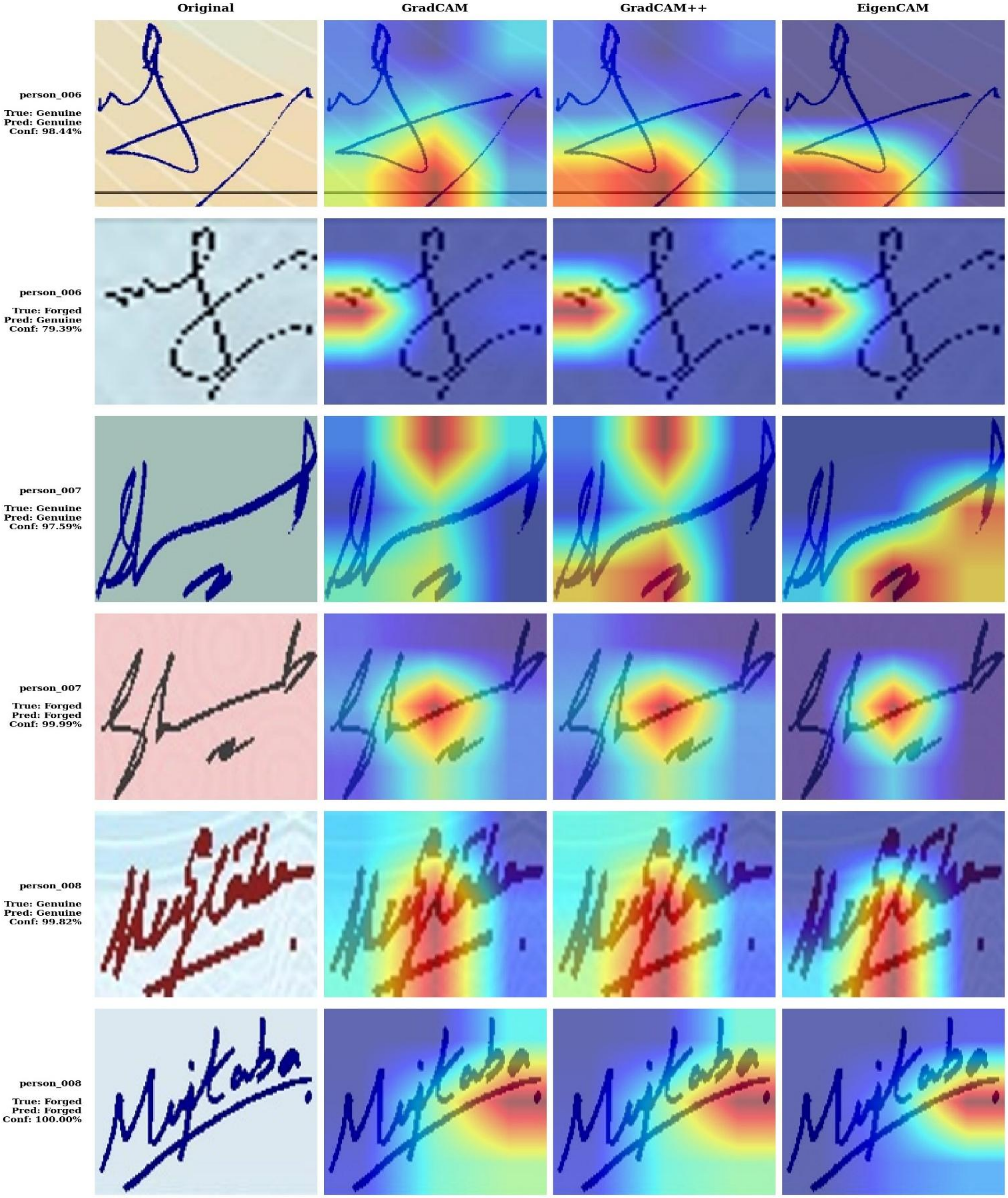

Figure 11(b). InceptionResnetV1 explainability maps for genuine and forged signatures of persons 006, 007, and 008.

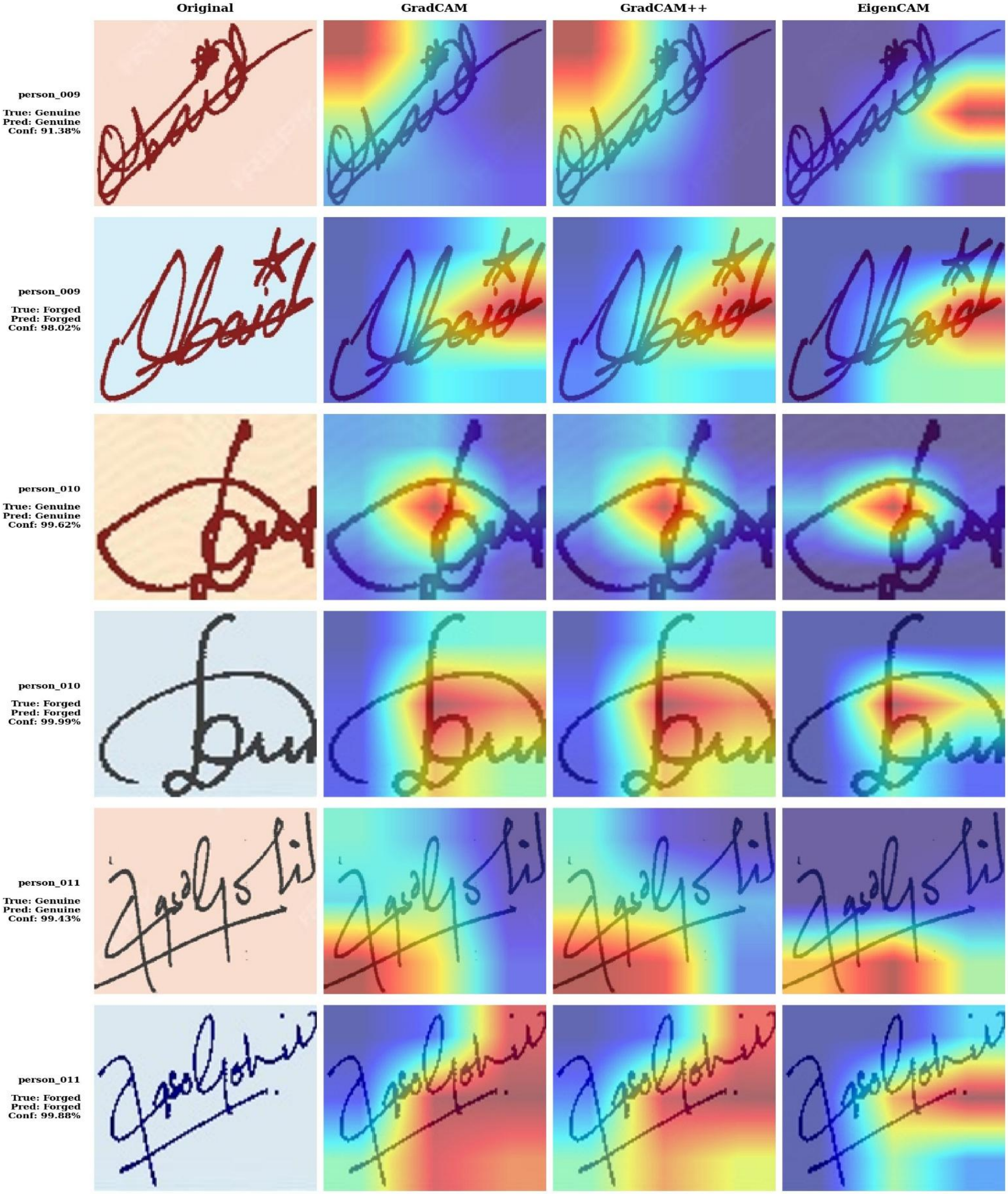

Figure 11(c). InceptionResnetV1 explainability maps for genuine and forged signatures of persons 009, 010, and 011.

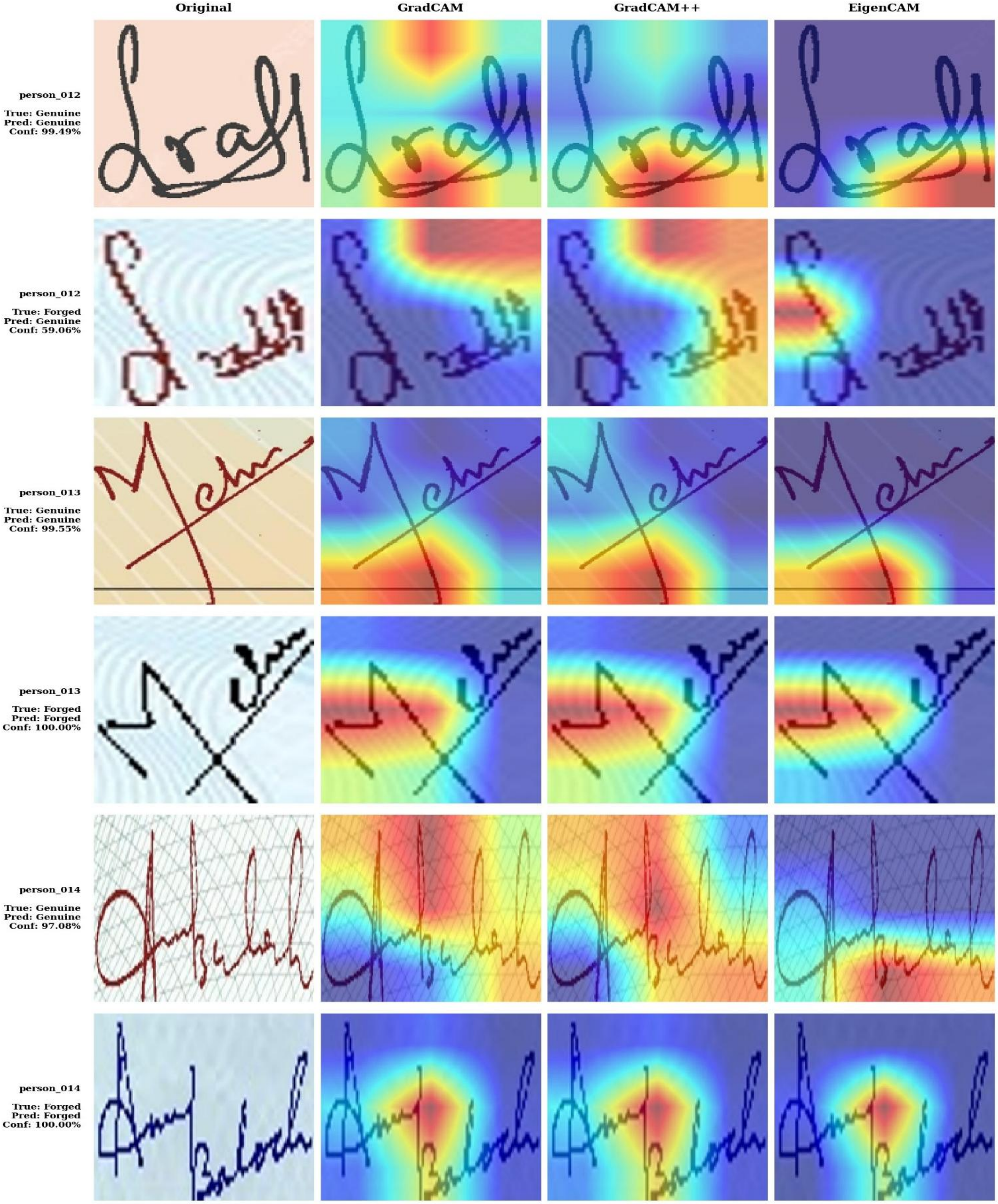

Figure 11(d). InceptionResnetV1 explainability maps for genuine and forged signatures of persons 012, 013, and 014.

## 8.9 Interpretability Analysis of ViT-B/16 Using Grad-CAM, Grad-CAM++, and EigenCAM

To interpret ViT-B/16's predictions, we applied Grad CAM, Grad CAM++, and EigenCAM to visualize which regions drove classification of genuine and forged signatures. Figure. 12(a) – 12(d). shows representative maps across several individuals. Grad CAM and Grad CAM++ are built around convolutional gradients, and this shows in their output on a transformer: the activation maps come out noisy and don't localize well, since ViT lacks the smooth convolutional feature maps these methods depend on. EigenCAM, by contrast, works directly on the patch embeddings and produces far more coherent, well-localized regions, making it the better fit for explaining ViT's decisions.

Even so, where Grad CAM and Grad CAM++ do respond, and consistently in EigenCAM's output, activation aligns with meaningful handwriting structures rather than background. For genuine signatures, maps highlight loops, pen trajectories, and stroke intersections; Persons 005, 008, 009, 011, and 014 show strong response along the main writing path, while Persons 001, 003, 006, and 010 show attention around loops and intersecting strokes. For forged signatures, including Persons 001, 007, 010, 012, and 013, attention concentrates on altered strokes and modified intersections, often near the initial writing region or major crossings.

Overall, EigenCAM offers the clearest and most reliable explanation for ViT-B/16, capturing genuine handwriting structure with minimal dependence on background, while Grad CAM and Grad CAM++ remain less suited to transformer architectures.

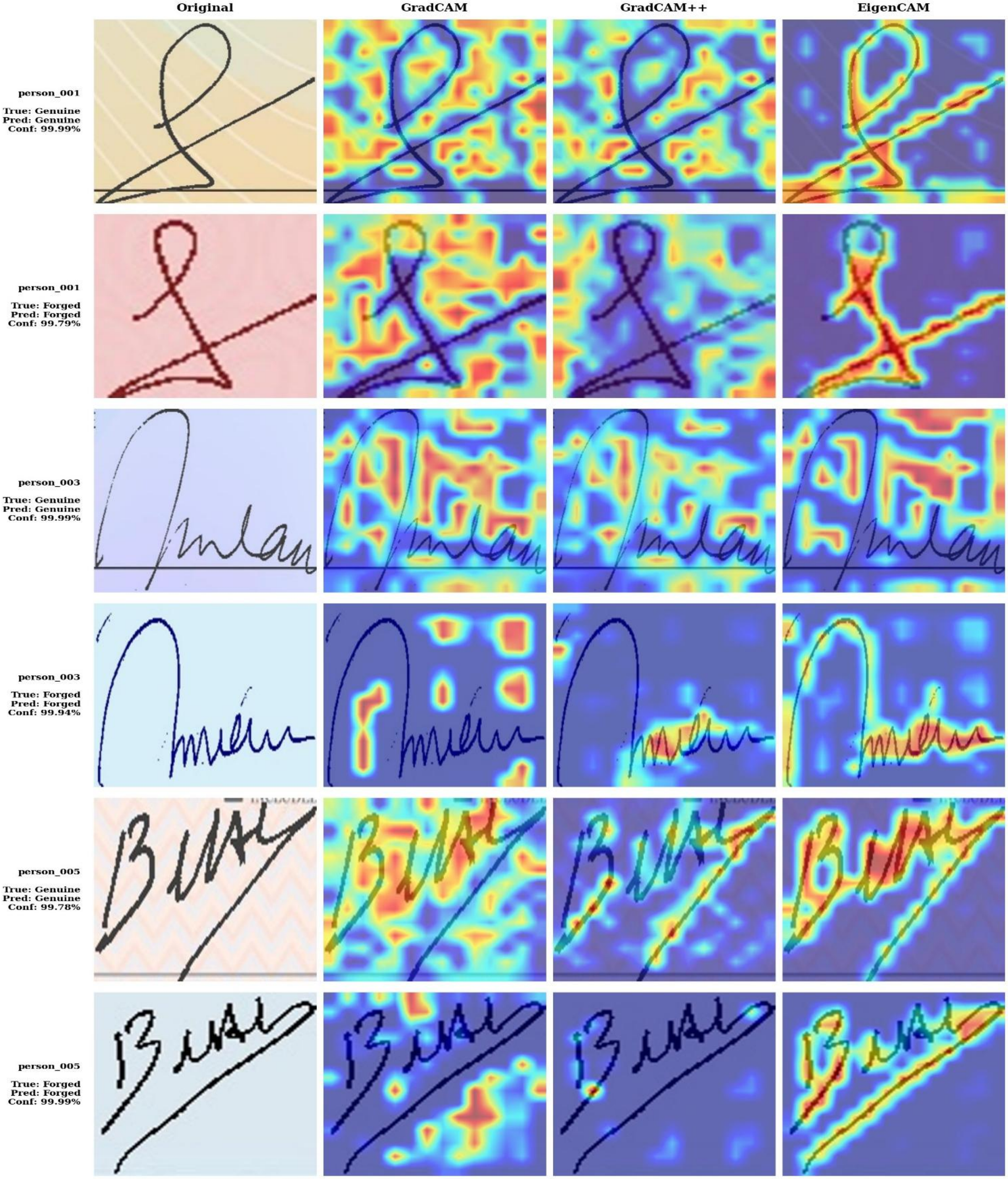

Figure 12(a). ViT-B/16 explainability maps for genuine and forged signatures of persons 001, 003, and 005.

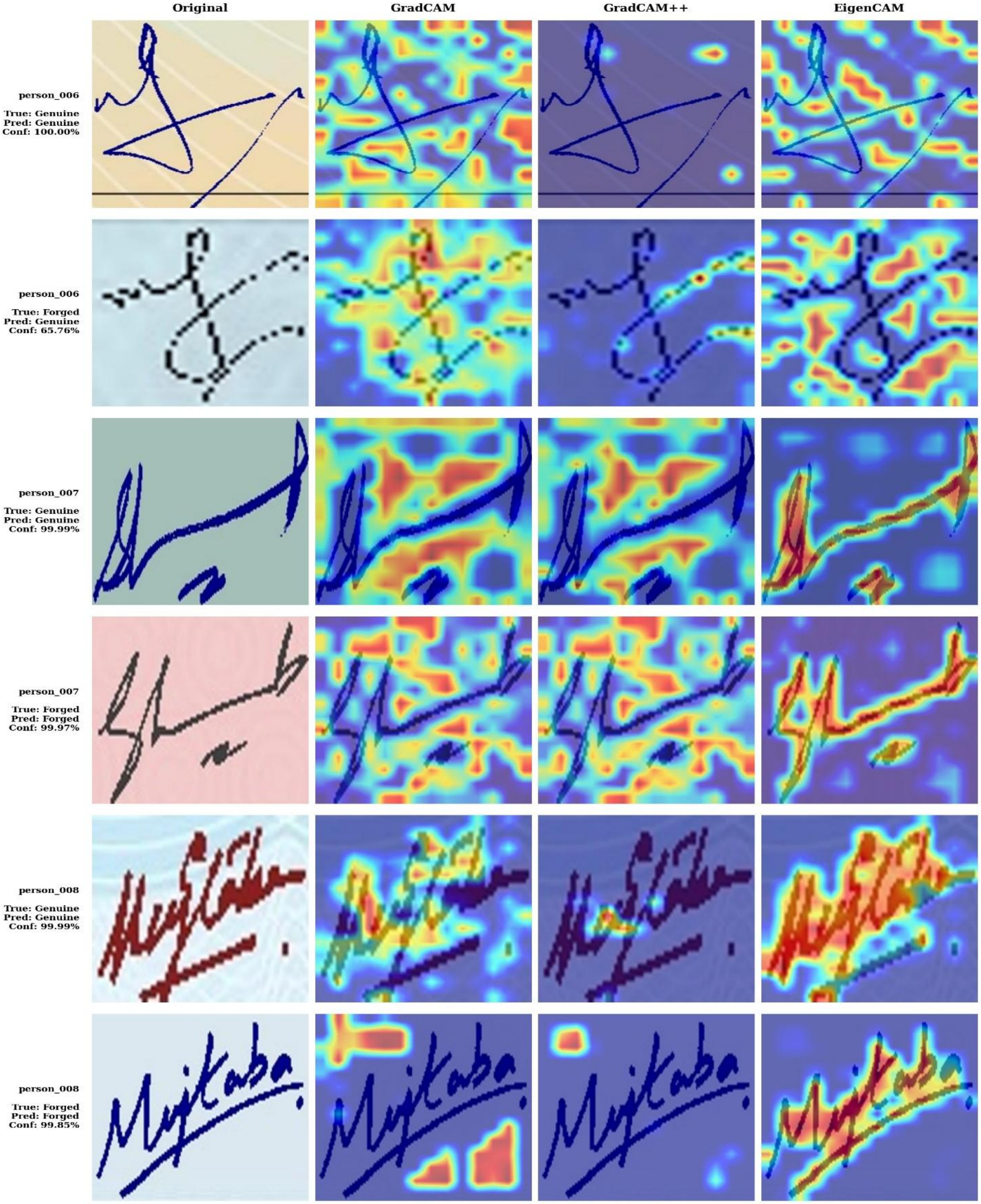

Figure 12(b). ViT-B/16 explainability maps for genuine and forged signatures of persons 006, 007, and 008.

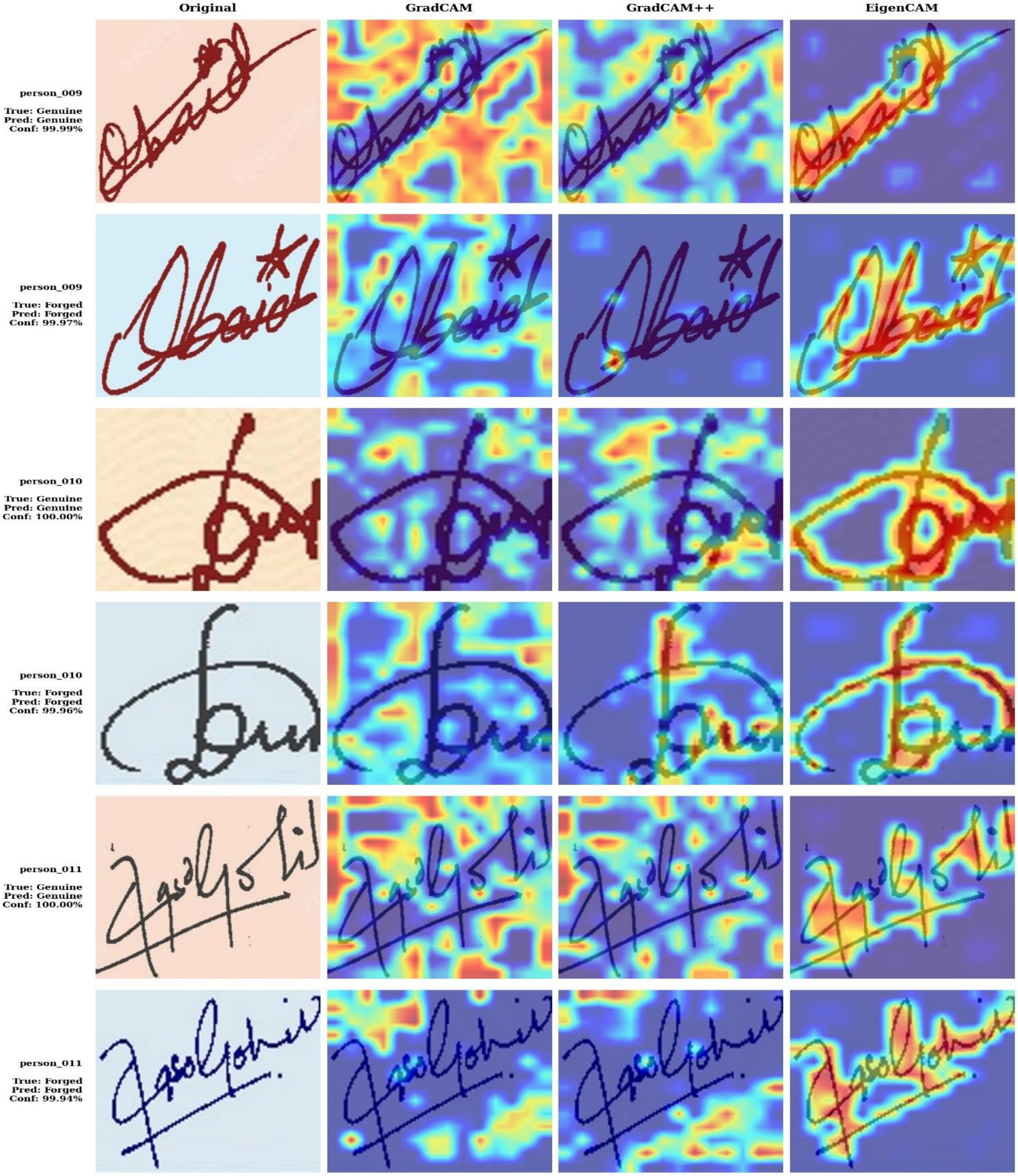

Figure 12(c). ViT-B/16 explainability maps for genuine and forged signatures of persons 009, 010, and 011.

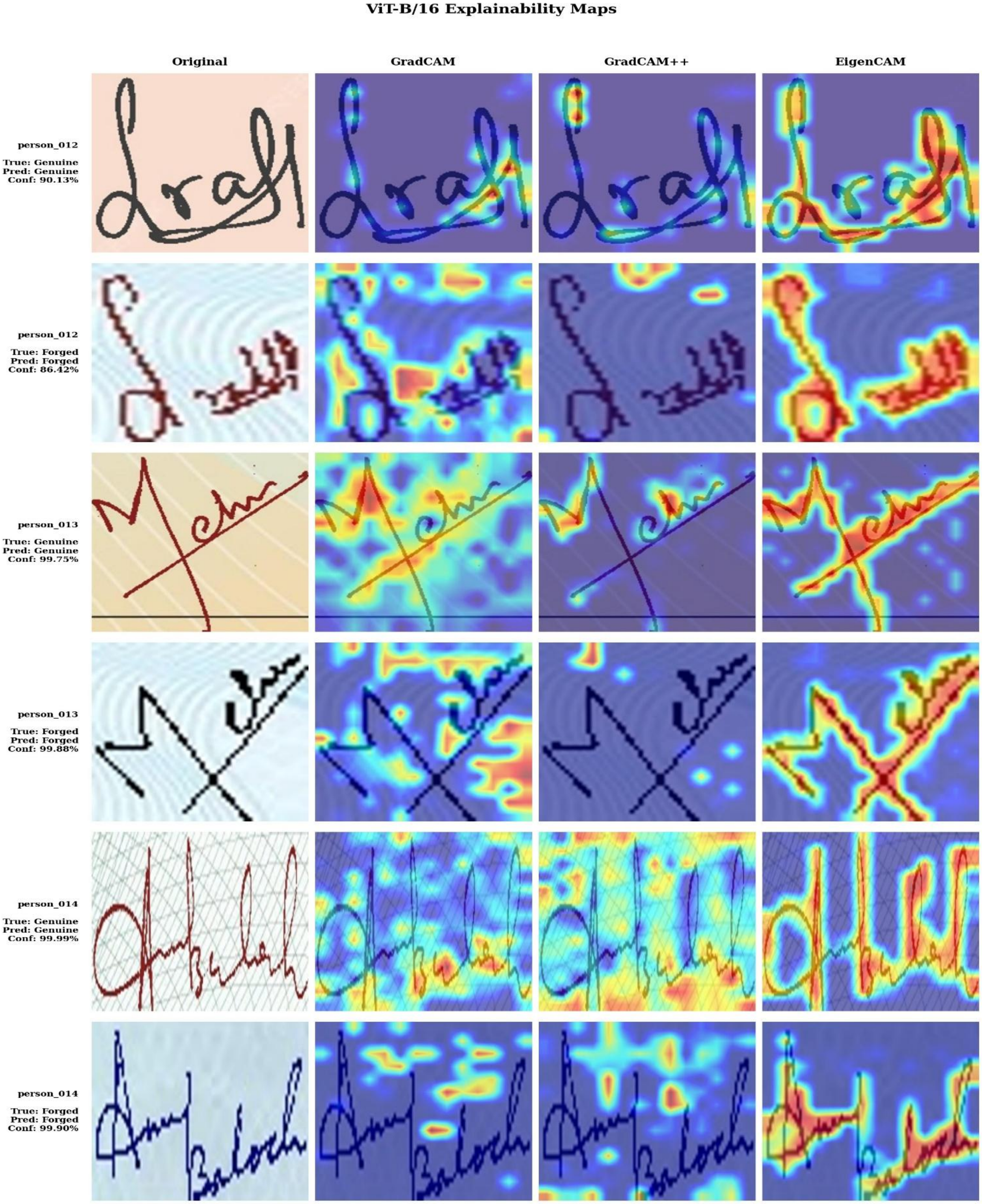

Figure 12(d). ViT-B/16 explainability maps for genuine and forged signatures of persons 012, 013, and 014.

# 9. Conclusions

This work presents a structured, explainable cheque signature verification system that combines object detection, deep learning classification, and explainability in one pipeline. The first stage uses a YOLO based detector trained on ten different cheque layouts, which helps it avoid memorising fixed positions and instead learn cheque components properly, isolating the signature region from other handwritten and printed content. The second stage uses a fine-tuned ResNet50 for binary classification under a writer-dependent setup, covering 12 individuals and 2,880 signature samples, with stratified sampling keeping genuine and forged counts balanced per person. The model performed strongly, reaching 99.48% test accuracy, perfect recall for forged signatures (100%), near-perfect AUC (99.9%), and very few false rejections. Comparing architectures showed residual networks learning stroke-level features better than other CNNs, while a triplet loss-based metric learning approach gave good embedding separation but fell short of direct classification's accuracy. Grad CAM, Grad CAM++ and EigenCAM analysis confirmed the model focuses on signature ink alone, particularly loops, crossings, and curves, ignoring background and layout, evidence that it's learning real handwriting patterns rather than noise. Future work could explore writer-independent models, new datasets, risk-based threshold tuning, and lightweight deployment.